%% file: main.tex
\documentclass[11pt,a4paper]{article}
\usepackage{latexml}
\usepackage[T1]{fontenc}
\usepackage{lmodern,amsmath,amssymb,graphicx,booktabs,tabularx,xurl,longtable}
\usepackage[margin=25mm]{geometry}
\iflatexml\else
\usepackage{sectsty}
\allsectionsfont{\raggedright\hyphenpenalty=10000\exhyphenpenalty=10000}
\fi
\usepackage[authoryear,round]{natbib}
\usepackage[colorlinks=true,citecolor=blue,linkcolor=blue,urlcolor=blue]{hyperref}
\iflatexml\else
\usepackage{authblk}

\fi

\hypersetup{pdftitle={A Simulation Framework for Evaluating Deep-Sea Nodule Collection Using Digital Asset Decoupling and Robot-Centric Streaming},pdfauthor={Shimin Yu, Can Xue, Changhong He, Kesuan Gong, Ziyi Sun, Bingchen Liang}}
\iflatexml\else
\title{A Simulation Framework for Evaluating Deep-Sea Nodule Collection Using Digital Asset Decoupling and Robot-Centric Streaming}
\fi

\iflatexml\else
\author[1]{\mbox{Shimin Yu\textsuperscript{\textdagger}}}
\author[1]{\mbox{Can Xue\textsuperscript{\textdagger}}}
\author[1,2]{\mbox{Changhong He\textsuperscript{\textdaggerdbl}}}
\author[1]{\mbox{Kesuan Gong}}
\author[1]{\mbox{Ziyi Sun}}
\author[1]{\mbox{Bingchen Liang\textsuperscript{*}}}
\affil[1]{College of Engineering, Ocean University of China, Qingdao 266100, China}
\affil[2]{School of Mechanical Engineering and Automation, Beihang University, Beijing 102206, China}
\fi
\date{}
\begin{document}
\iflatexml
\input{html_frontmatter}

\else
\maketitle
\begin{center}
\footnotesize
\textsuperscript{\textdagger} Equal contribution.\\
\textsuperscript{\textdaggerdbl}Project Leader.\quad
\textsuperscript{*}Corresponding author: \href{mailto:bingchen@ouc.edu.cn}{bingchen@ouc.edu.cn}.
\end{center}
\begin{abstract}
\input{abstract}
\end{abstract}

\fi
\setlength{\bibsep}{3pt}
\input{paper}

\bibliographystyle{cas-model2-names}
\bibliography{references}
\end{document}

%% file: html_frontmatter.tex
\title{\textbf{A Simulation Framework for Evaluating\\Deep-Sea Nodule Collection Using Digital Asset\\Decoupling and Robot-Centric Streaming}}
\date{}
\maketitle
\begin{center}
\begin{tabular}{ccc}
\textbf{Shimin Yu}\textsuperscript{\textdagger} &
\textbf{Can Xue}\textsuperscript{\textdagger} &
\textbf{Changhong He}\textsuperscript{\textdaggerdbl}\\
Ocean University of China & Ocean University of China & Ocean University of China\\
& & Beihang University\\[1em]
\textbf{Kesuan Gong} &
\textbf{Ziyi Sun} &
\textbf{Bingchen Liang}\textsuperscript{*}\\
Ocean University of China & Ocean University of China & Ocean University of China
\end{tabular}

\textsuperscript{\textdagger} Equal contribution.\\
\textsuperscript{\textdaggerdbl}Project Leader.\quad
\textsuperscript{*}Corresponding author: \href{mailto:bingchen@ouc.edu.cn}{bingchen@ouc.edu.cn}.
\end{center}
\section*{Abstract}
\input{abstract}

\noindent\textbf{Keywords:} Deep-sea mining; Polymetallic nodules; Simulation-based evaluation; Digital asset decoupling; Robot-centric streaming; Autonomous underwater vehicles\par

%% file: abstract.tex
Deep-sea polymetallic nodules are a potential source of critical metals, and their collection requires sustained operation over wide seabed areas. Costly, poorly repeatable offshore trials make simulation important for comparing collection concepts. Scene construction requires accurate geometry and kinematics for contact-critical robot components, but equally detailed reconstruction of numerous environmental objects demands substantial effort. We therefore propose digital asset decoupling: CAD models represent critical robot components, while AI-assisted 3D generation supplies environmental objects for mesh simplification and scaling. Full-field loading also consumes substantial memory, whereas local loading risks losing nodule identities and collection states during unloading and revisits. Robot-centric streaming activates nearby objects while retaining global nodule records. Under an idealized moving-collection rule, streaming reproduced full-scene capture histories and reduced peak process memory by up to 77.8\%. A conventional tracked collector's MuJoCo results were comparable in magnitude to engineering references, supporting model credibility. The framework then estimated performance for a proposed distributed fleet of four autonomous underwater vehicles (AUVs). The fleet had lower field recovery under normal operation but smaller relative reductions in collected mass under identical single-unit pause schedules scaled to respective normal mission durations. Together, these methods support repeatable assessment of collection concepts and operational continuity over wide seabed areas.

%% file: paper.tex
\section{Introduction}
\label{sec1}
Deep-sea polymetallic nodules are a potential source of metals for industrial technologies \citep{hein2013,miller2018}. Collecting these resources requires robotic systems to carry out repeated collection and transport operations over extended seabed areas. Assessing their performance through offshore trials is costly, and variations in environmental conditions make comparisons difficult to reproduce \citep{Zhang2022DAVE}. Simulation allows collection concepts to be examined under controlled conditions. For sustained collection, the simulated environment must represent robot--nodule interactions and retain the history of resource removal as the robot moves through the field.

Research on nodule collection has addressed perception, vehicle control, and coverage planning. \citet{Cui2024NoduleGrabbingPath} combined visual nodule detection with manipulator pickup-route planning. \citet{Chen2024MiningControl} investigated deep reinforcement learning for mining-vehicle navigation and obstacle avoidance, while \citet{Xing2024WideAreaCoverage} studied coordinated coverage by mining vehicles and a transfer station. These studies address how robots execute collection tasks. Evaluating the resulting mission performance also requires a simulation environment that can support repeated interactions over the collection route.

Existing underwater simulators provide several of the required capabilities. UWSim, UUV Simulator, and Stonefish support vehicle and intervention simulation \citep{prats2012,manhaes2016,cieslak2019}; HoloOcean supports sensing and multi-agent scenarios \citep{Potokar2022}. UNav-Sim and OceanSim emphasize visual simulation, synthetic data generation, and perception \citep{amer2023,song2025}, while MarineGym provides reinforcement learning environments for underwater control \citep{Chu2025MarineGym}. For wide-area nodule collection, these capabilities must be accompanied by suitable asset-construction workflows and management of the changing nodule inventory. This study addresses these two requirements.

The first difficulty arises from the different modeling requirements of robots and environmental objects. Robot geometry, joint relationships, and assembly constraints govern motion and contact and therefore require accurate geometric and kinematic models. A mining scene also contains numerous nodules, rocks, and background objects whose shapes and sizes vary. Applying the same detailed reconstruction process to every environmental object would impose substantial preparation effort. For nodules and obstacles, the task requires geometry at the prescribed physical scale for grasping and collision, together with variation in shape and appearance; an exact reconstruction of every physical specimen is unnecessary. Generative 3D models offer a source of textured meshes that can be adapted to these requirements \citep{Jun2023}. We therefore propose digital asset decoupling, which allocates modeling effort according to each object's role and required detail. Contact-critical robot components are modeled in CAD, while environmental objects are prepared through AI-assisted 3D generation, mesh simplification, and scaling. This division preserves control over robot geometry and kinematics while allowing environmental variation to be supplied through a reusable asset library.

The second difficulty is retaining collection history while limiting scene memory. Loading every nodule makes memory requirements grow with field size. Dynamic bathymetry loading in DAVE demonstrates how underwater scenes can be updated during operation \citep{Zhang2022DAVE}. Nodule collection introduces a further requirement because the resource inventory changes as material is removed. When a robot returns to a previously visited region, local scene loading must recover the remaining inventory without restoring harvested nodules. We address this requirement through robot-centric streaming. Deterministic nodule identities, a fixed-capacity object pool, and persistent collection records allow nearby objects to be activated while preserving collection history across unloading and revisits.

These two methods constitute the methodological contributions of a MuJoCo-based framework for evaluating deep-sea nodule collection. Digital asset decoupling determines how models are constructed for the required interactions, while robot-centric streaming manages the active nodule population and persistent collection history during execution. Together, they connect the preparation of assets for individual collection tasks with resource management over the mission.

Evaluation first compares streaming with full-scene loading under an idealized moving-collection rule to check state consistency and memory use. The framework is then assessed using a conventional tracked collector, for which published engineering data provide a reference for the magnitude of the simulated collection outputs. This assessment establishes an engineering basis for the subsequent application to a proposed fleet of four autonomous underwater vehicles (AUVs). The two configurations are compared under normal operation and single-unit pause schedules scaled to their respective normal mission durations.

The framework is presented in Section~\ref{sec:framework}, followed by the system and task models in Section~\ref{sec:system_task_modeling}. Sections~\ref{sec:streaming_validation}--\ref{sec:exp:system} report streaming verification, assessment with the tracked collector, and the distributed application and system comparisons, respectively. Section~\ref{sec:conclusion} concludes the paper.

\section{Simulation Framework}
\label{sec:framework}

\subsection{Overview of the Simulation Framework}
\label{subsec:framework_overview}

\begin{figure}[!htbp]
    \centering
    \includegraphics[width=\linewidth]{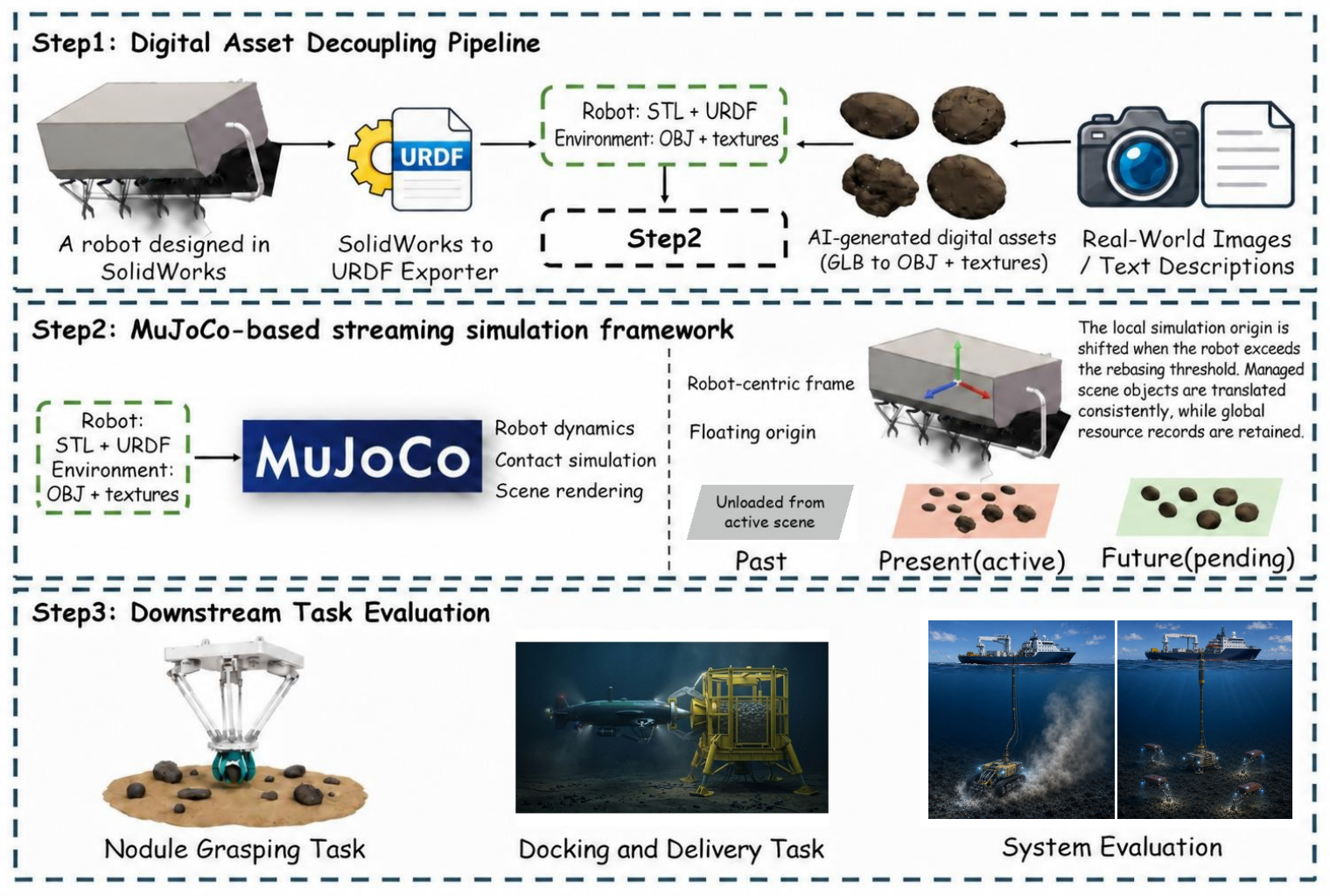}
    \caption{Overview of the proposed streaming evaluation framework for deep-sea nodule collection. The framework consists of three stages: digital asset generation and decoupling, MuJoCo-based task simulation with robot-centric scene streaming, and downstream task evaluation.}
    \label{fig:framework}
\end{figure}

The framework connects asset preparation, task execution, and performance evaluation (Fig.~\ref{fig:framework}). Digital asset decoupling determines how robot and environmental models are constructed to meet the requirements of a collection task. Robot-centric streaming manages the local nodule population and collection history as the task progresses. The two methods therefore address model preparation and scene management at different stages of the same simulation workflow.

Prepared assets, task configurations, and control commands form the simulation inputs. Perception, inverse kinematics, and control operate through the task interface, while MuJoCo computes motion, contact interactions, and constraints and renders observations for visual perception \citep{todorov2012}. Streaming updates the loaded nodule population and local coordinates while preserving global identities and collection records. Task outcomes, elapsed times, and collected masses are recorded during execution and aggregated over the specified collection, transport, and delivery stages to estimate mission performance.

\subsection{Digital Asset Generation and Decoupling}
\label{subsec:digital_assets}

The construction requirements of an asset depend on its role in the collection task. Vehicle bodies, manipulators, grippers, and docking interfaces require controlled dimensions, joint relationships, and assembly geometry because these properties determine motion, reachability, and contact. Nodules and obstacles require geometry at prescribed physical scales for grasping and collision, together with variation in shape and appearance. Background objects primarily provide visual context. Digital asset decoupling assigns CAD modeling and AI-assisted generation to these different requirements, allowing environmental variation to be prepared without reconstructing every object as a specific physical specimen.

Robotic assets are designed or reconstructed in CAD to preserve the dimensions and assembly relationships required by their task models. STL meshes provide geometry, while URDF descriptions specify link frames, joints, kinematic structure, and inertial properties. These descriptions are used to construct MJCF models, in which actuators, contact settings, and closed-loop constraints are configured for simulation. Manipulator and gripper models are constructed separately and assembled through coordinate transformations and the integration of their constraints and actuators. This workflow retains explicit control over the geometry and kinematics of the collection mechanisms.

\begin{figure}[!htbp]
\centering
\includegraphics[width=\linewidth]{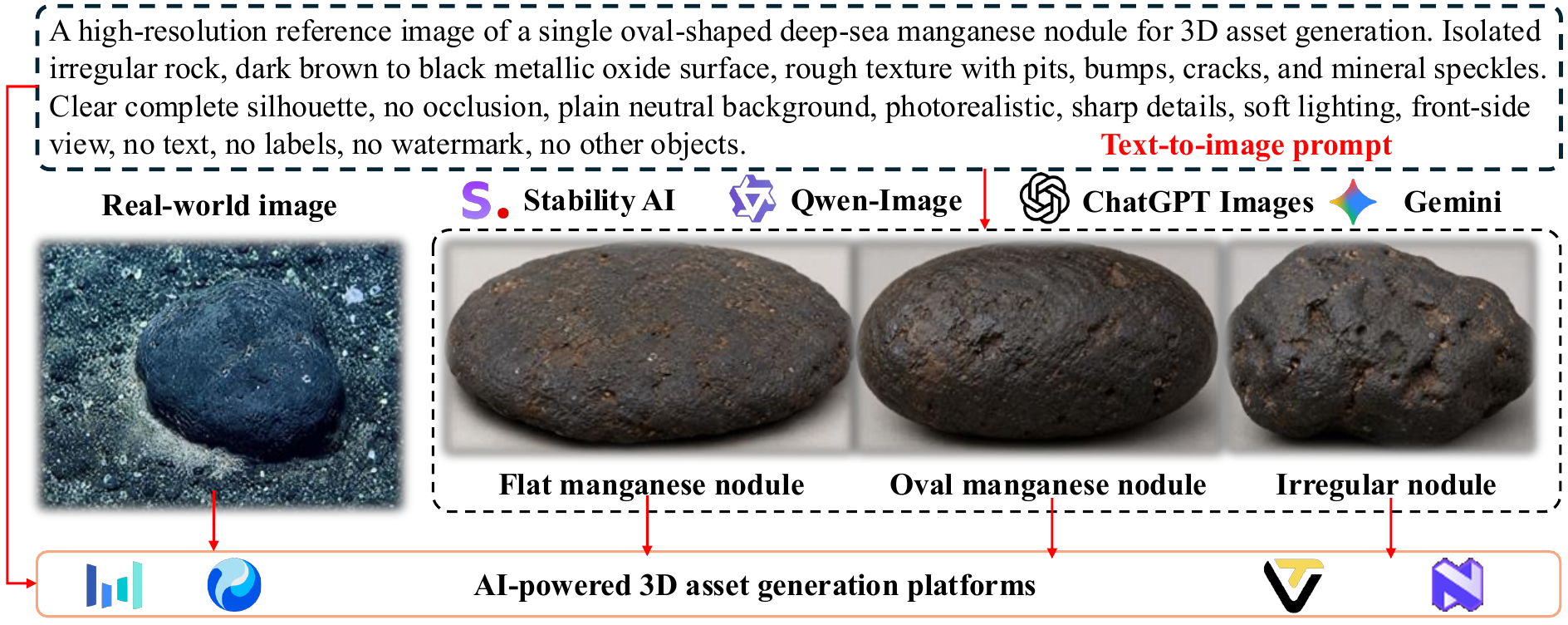}
\caption{AI-assisted 3D asset generation pipeline for deep-sea mining simulation. Real-world seabed images and text prompts are used to generate diverse environmental assets such as nodules, rocks, and obstacles for downstream simulation. The displayed prompt is a representative example for an oval-shaped nodule; shape descriptors are varied accordingly to generate flat and irregular morphologies.}
\label{fig:sanwei}
\end{figure}

Environmental asset generation uses seabed images and text prompts as references for shape and appearance (Fig.~\ref{fig:sanwei}). The nodule library includes spherical, ellipsoidal, flat, and irregular forms. Generated GLB models undergo mesh simplification, scaling to prescribed physical dimensions, and texture processing before export as OBJ meshes with associated materials and textures. The resulting library supplies reusable forms for field construction; individual nodule locations, sizes, and shape labels are assigned by the procedural generator described in Section~\ref{subsec:streaming_simulation}.

Both construction workflows converge at scene assembly, where assets receive the visual and collision representations required by the task. Visual geometry and textures supply the rendered observations used for perception; collision geometry represents the surfaces involved in contact. Physical dimensions and mass properties are specified separately from appearance. In particular, nodule masses follow the size and density assumptions adopted for each experiment. The environment and collection models in Section~\ref{sec:system_task_modeling} specify how the assembled assets participate in the simulated interactions. Thus, the construction workflows are separated according to modeling requirements, while their outputs are integrated within a common task scene.

\subsection{Robot-Centric Streaming Simulation}
\label{subsec:streaming_simulation}

\begin{figure}[!htbp]
\centering
\includegraphics[width=\linewidth]{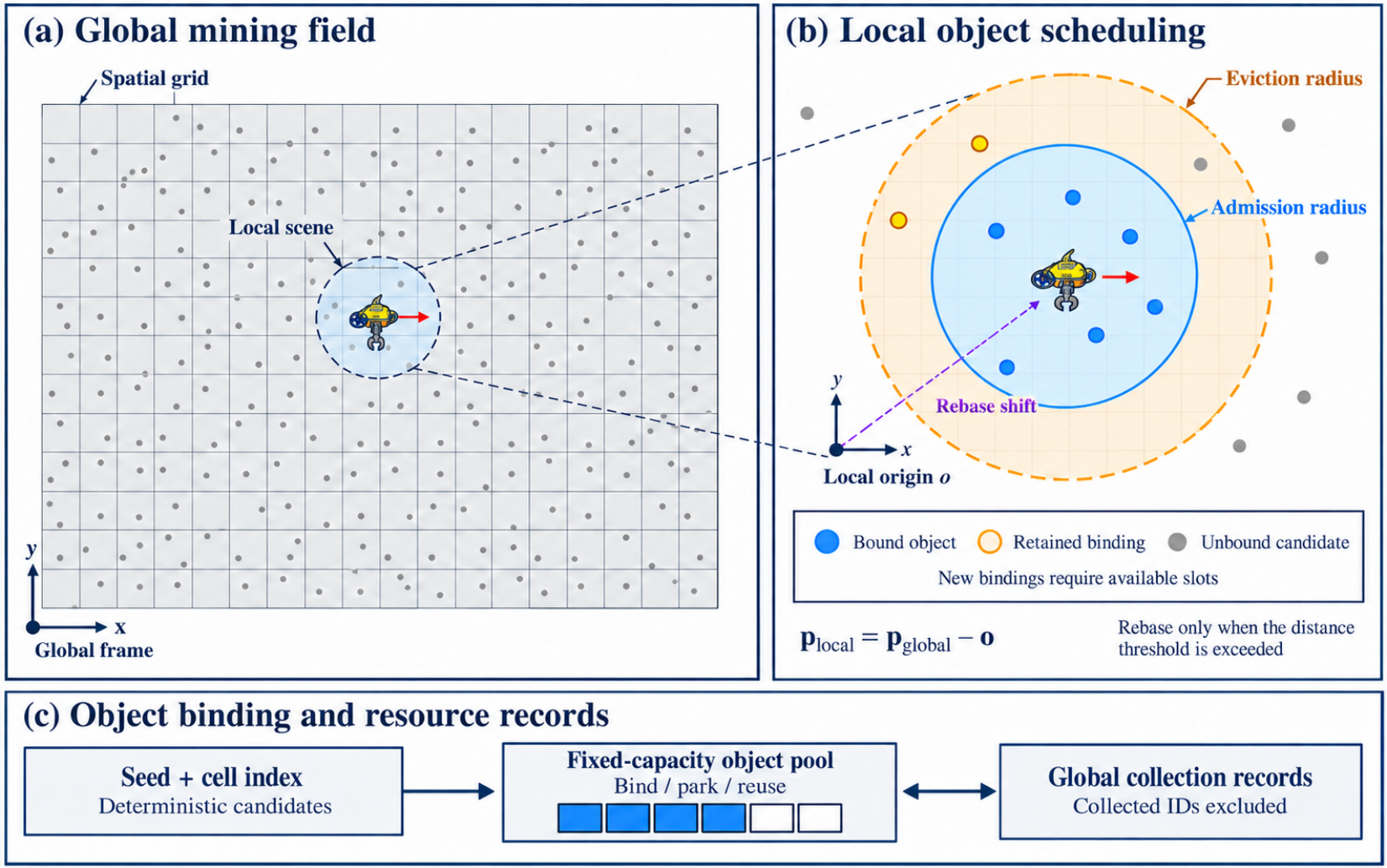}
\caption{Schematic illustration of robot-centric streaming simulation.}
\label{fig:asset_pipeline}
\end{figure}

As the robot traverses a mining field, the active scene requires only the nodules near the current task location. Robot-centric streaming separates the global resource description from its temporary physical representation (Fig.~\ref{fig:asset_pipeline}). Global identifiers and initial properties define the nodules in the field, persistent collection records identify those already removed, and a fixed-capacity object pool supplies the bodies used to represent nearby nodules. A slot can therefore be reused for another nodule without changing the identity or collection history of either object. Floating-origin coordinate management maintains the relationship between this local scene and the global field.

Origin-centric coordinate management has been investigated to mitigate position-dependent numerical errors in large virtual environments \citep{thorne2005}. The floating-origin scheme maintains a translation between the global world frame and the local simulation frame. With aligned coordinate axes, an object's local position is expressed as
\begin{equation}
    \mathbf{p}_{\mathrm{local}}
    = \mathbf{p}_{\mathrm{global}} - \mathbf{o},
    \label{eq:streaming_coordinates}
\end{equation}
where $\mathbf{o}$ denotes the position of the local simulation origin in the global frame. When the robot reference position exceeds a prescribed distance from the local origin, the origin and managed scene objects are translated consistently:
\begin{equation}
    \mathbf{o}' = \mathbf{o} + \boldsymbol{\delta},
    \qquad
    \mathbf{p}_{\mathrm{local}}'
    = \mathbf{p}_{\mathrm{local}} - \boldsymbol{\delta}.
    \label{eq:streaming_rebase}
\end{equation}
Here, $\boldsymbol{\delta}$ is the translation applied during rebasing. The simultaneous update of the origin and local positions preserves the global positions and relative spatial relationships of the translated objects. The physical adapter translates the managed bodies without resetting their orientations or velocities. Nodule identifiers and collection records remain referenced to the global field throughout this coordinate update.

The procedural world generator constructs nodule metadata on demand from a global seed and spatial-cell indices. Deterministic hashing of the seed, cell coordinates, and object indices determines nodule identifiers, initial positions, sizes, and shape labels. Revisiting a cell therefore reconstructs the same initial resource description independently of visitation order. Collection records are stored separately and used to filter already collected identifiers from each query. The remaining candidates retain their global identities even when assigned to different physical slots on a later visit. Obstacle layouts and background assets are configured through separate scene-construction procedures.

The object pool contains rigid-body slots allocated when the physics model is compiled. At each scene update, nearby candidates are queried and collected identifiers are excluded. A hysteresis policy retains existing uncollected bindings within an eviction radius and releases bindings beyond it. New candidates within a smaller admission radius are assigned to available slots according to distance. The two radii reduce repeated loading and unloading when the robot moves near a loading boundary. Each admitted nodule is represented at its local position with the dimensions and mass associated with its global identity.

When the task's collection criterion is met, the nodule identifier is added to the persistent collection record and its physical representation is removed from the operational scene. Its slot becomes available for subsequent reuse. Unbound slots are parked outside the operational workspace, hidden from rendering, and reset during simulation steps. Scene updates therefore change bindings and body properties while preserving the compiled model topology. The pool bounds the number of instantiated nodules; collection records and cached procedural data contribute additional memory.

Complete local representation requires sufficient pool capacity for retained bindings and new admissions. If capacity is exhausted, additional candidates remain unloaded. The capacity and loading radii must therefore be chosen together so that all nodules within the task's interaction region can be represented at each update. Section~\ref{sec:streaming_validation} checks eligible admissions as well as capture histories under a prescribed collection rule, with the capture region contained within the admission region.

The reconstruction rule described here preserves initial resource identities and collection history. In the verification case, uncollected nodules remain at their initial positions, so their generated properties suffice for reconstruction after unloading. Extending this rule to uncollected nodules displaced by contact would additionally require their evolving positions and velocities to persist across unloading and readmission. The verification in Section~\ref{sec:streaming_validation} addresses resource and collection-state consistency under its stated assumptions.

\subsection{Evaluation Protocol and Outputs}
\label{subsec:evaluation_protocol}

Each task specifies its inputs, success criterion, and termination condition. Methods compared on the same task use consistent scene instances, environmental parameters, initial conditions, and random-seed rules, together with identical success and termination criteria. Common collection settings are given in Section~\ref{sec:exp:setup}, with case-specific parameters in Sections~\ref{sec:experiments} and~\ref{sec:exp:system}.

The framework records completion status, simulated duration, and task-specific errors or failure categories for each execution. These records determine success rates, timing statistics, and the distribution of failure outcomes; each reported sample specifies whether it includes successful episodes or all episodes. Nodule identifiers and collection states provide the corresponding resource records, from which collected mass and remaining inventory are obtained without duplicate counting. Recovery and production measures use the inventory reference and time interval defined for the reported task.

The local streaming procedure in Section~\ref{subsec:streaming_simulation} is expressed with respect to one robot reference. For the four-AUV application, collection tasks are assigned to fixed operating partitions. Collection records from these partitions are combined with travel and delivery durations to evaluate fleet performance. Fleet completion time is determined by the longest individual mission. Section~\ref{subsec:distributed_settings} gives the partitioning and estimation procedure.

Collection, transport, and delivery are treated as distinct accounting endpoints. Each reported output specifies the material-transfer boundary and the stages included in its duration. These definitions allow task records to be related to mission outputs while making the scope of the conventional and distributed cases explicit.

\section{Modeling of Collection Systems and Tasks}
\label{sec:system_task_modeling}

\begin{figure}[!htbp]
    \centering
    \includegraphics[width=\linewidth]{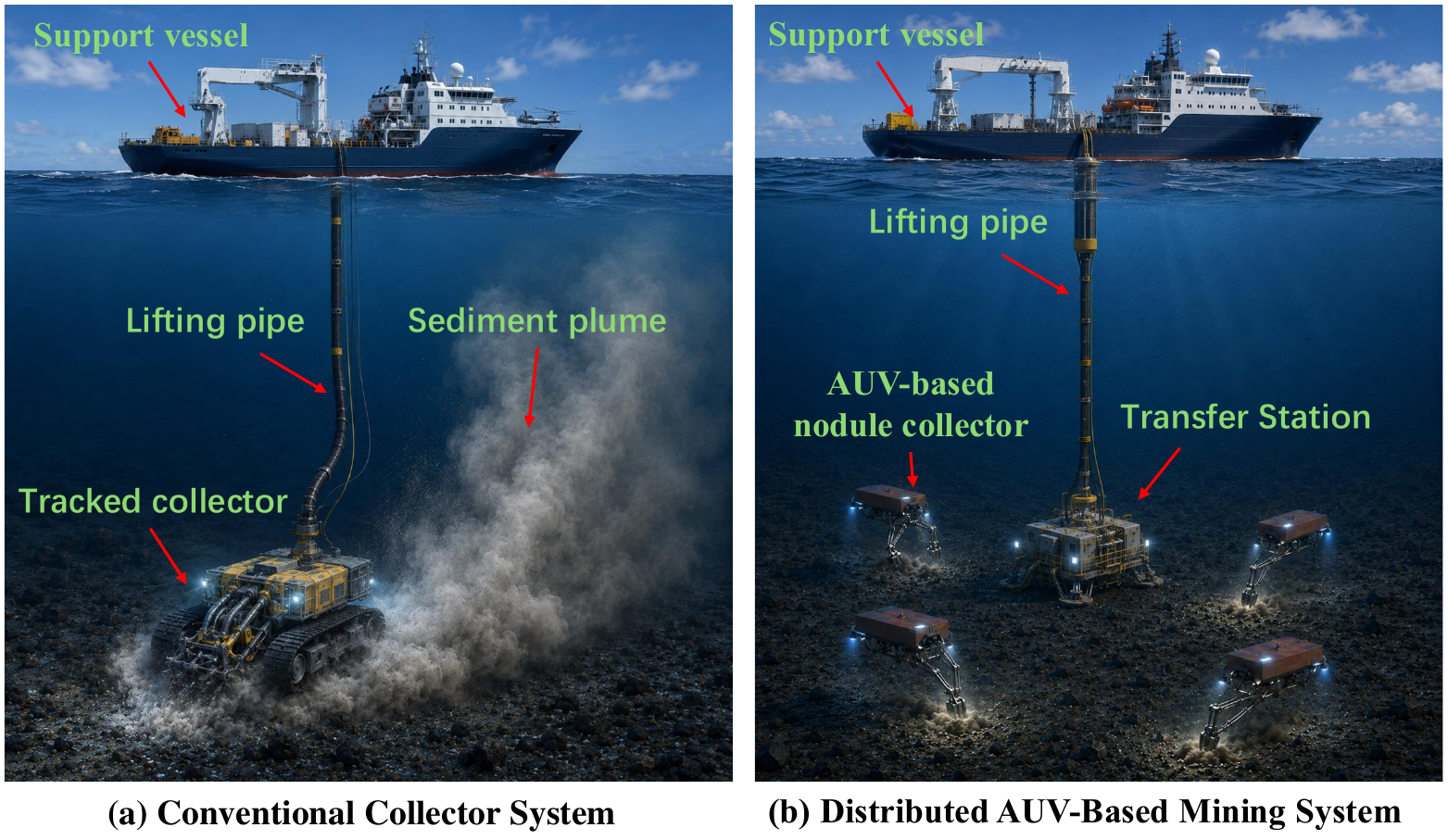}
    \caption{Schematic comparison of a conventional tracked-collector system and a proposed distributed AUV system. (a) The conventional system has a tracked collector, lifting pipe, and support vessel. (b) The proposed system has multiple AUV-based collectors and a transfer station.}
    \label{fig:comparison}
\end{figure}

The two collection configurations use different mechanisms within the
same simulation framework (Fig.~\ref{fig:comparison}). The conventional tracked
collector uses jet-driven pickup, while the proposed AUV units collect
nodules with manipulators and grippers and return them to a transfer
station. The asset workflows in Section~\ref{subsec:digital_assets}
provide the equipment geometry and reusable environmental models.
This section specifies how these assets participate in the environment,
collection interactions, and task sequences used in each configuration.
These models provide the basis for the tracked-collector assessment in
Section~\ref{sec:centralized_engineering} and the distributed application
in Section~\ref{sec:distributed_parametric}.

\subsection{Underwater Environment Modeling}
\label{subsec:underwater_environment}

Seabed geometry determines the spatial relationship between nodules
and collection equipment. Water forces affect nodule motion,
while visual settings determine the images available to the
perception module. A prescribed velocity disturbance is also defined
for the docking task.

\subsubsection{Seabed Terrain}
\label{subsubsec:seabed_terrain}

The seabed is represented by a height function $h(x,y)$. Depending
on the scenario, the model uses flat or randomly varying terrain:
\begin{equation}
h(x,y)=
\begin{cases}
0, & \text{flat terrain},\\
\sigma_h \xi(x,y), & \text{random terrain},
\end{cases}
\end{equation}
where $\sigma_h$ is the terrain height standard deviation, and
$\xi(x,y)$ is a random field normalized to zero mean and unit
standard deviation over the mining-field grid.

\begin{figure}[!htbp]
\centering
\includegraphics[width=\linewidth]{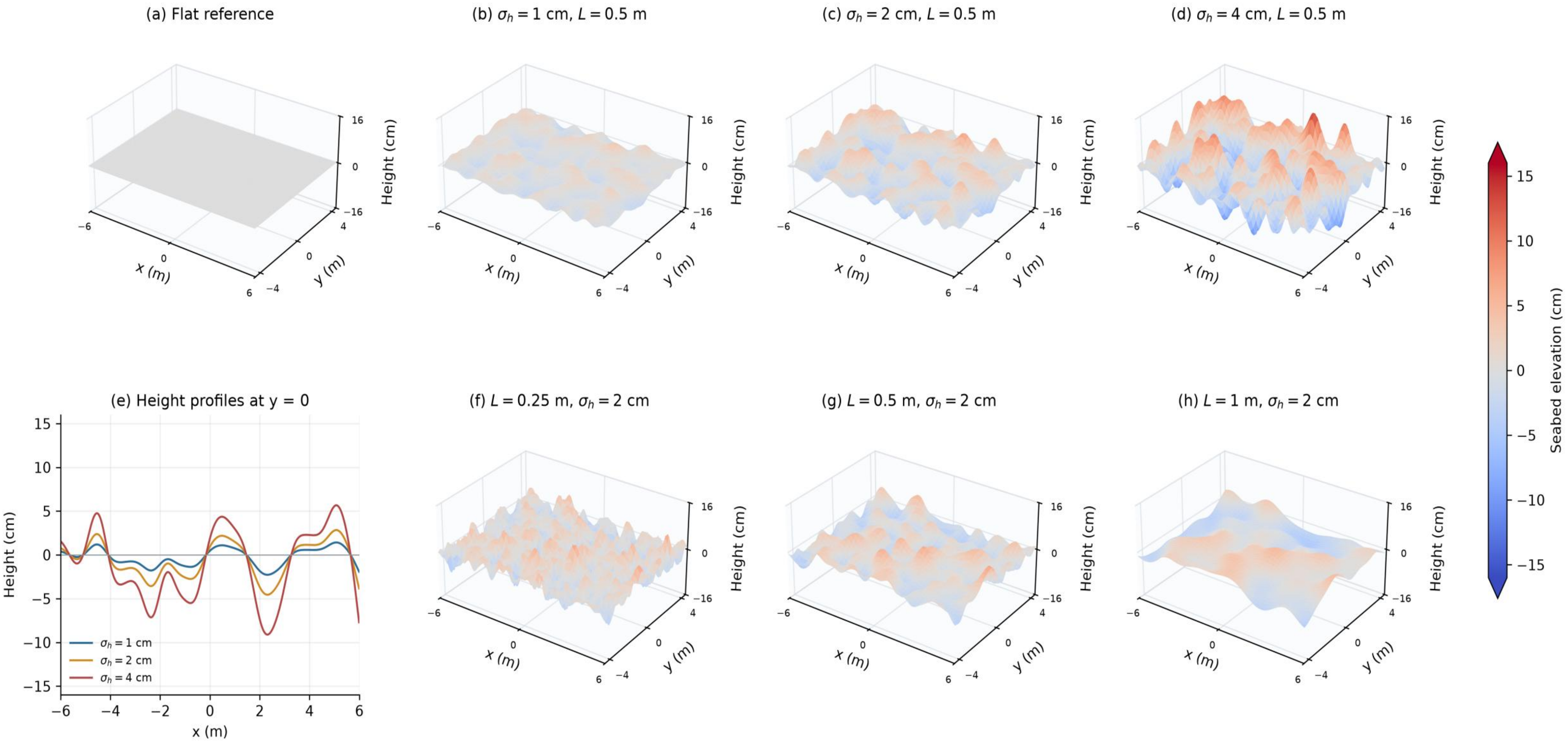}
\caption{Seabed terrain with varying height standard deviations and spatial correlation lengths. Vertical scale is exaggerated.}
\label{fig:terrain}
\end{figure}

Random terrain is generated by Gaussian filtering of seeded white
noise, with the target normalized spatial correlation function
\begin{equation}
R_{\mathrm{target}}(d)
=
\exp\left(-\frac{d^2}{2L^2}\right),
\end{equation}
where $d$ is the horizontal separation and $L$ is the nominal
spatial correlation length. The parameters $\sigma_h$ and $L$
control the magnitude and spatial scale of terrain variations,
respectively, as illustrated in Fig.~\ref{fig:terrain}.

\subsubsection{Water Effects and Current Disturbances}

\begin{figure}[!htbp]
\centering
\includegraphics[width=\linewidth]{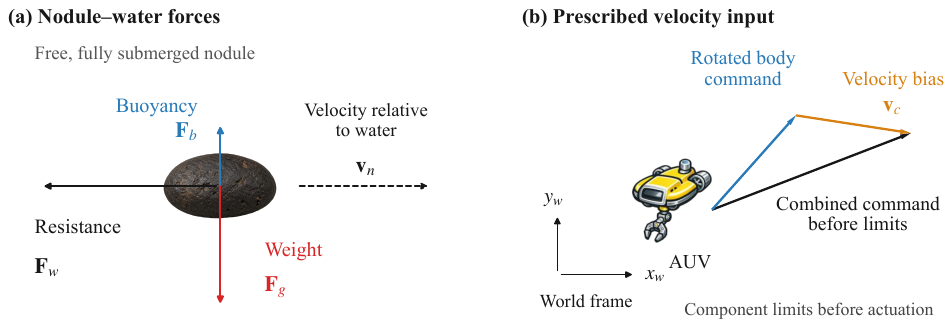}
\caption{Nodule--water forces and prescribed docking velocity input.
(a) Buoyancy, weight, and passive fluid resistance on a free, fully
submerged nodule; the dashed arrow indicates velocity relative to
water. (b) The rotated body command and prescribed velocity bias are
combined in the world frame. The black arrow represents the sum
before component-wise limiting and actuation.}
\label{fig:water}
\end{figure}

Water effects are represented through task-specific approximations.
Let $m_n$, $V_n$, and $\rho_n$ denote the nodule mass, the volume
used in the buoyancy approximation, and the corresponding assumed
density, respectively, with $m_n=\rho_n V_n$.
Figure~\ref{fig:water}(a) shows the forces on a free,
fully submerged nodule.
For fully submerged nodules, gravity and buoyancy are combined
using an effective-gravity approximation:
\begin{equation}
    \mathbf{F}_{gb}
    = (\rho_n-\rho_w)V_n\mathbf{g}
    = m_n\mathbf{g}_{\mathrm{eff}},
    \qquad
    \mathbf{g}_{\mathrm{eff}}
    = \left(1-\frac{\rho_w}{\rho_n}\right)\mathbf{g},
    \label{eq:nodule_effective_gravity}
\end{equation}
where $\rho_w$ is the water density and $\mathbf{g}$ is the
gravitational acceleration vector.
This approximation represents submerged nodule weight rather
than body-specific buoyancy throughout the robotic system.

Passive fluid resistance is computed using MuJoCo's inertia-based
fluid model. Its translational component, expressed in the local
equivalent-inertia frame, is
\begin{equation}
    \begin{aligned}
        f_{w,i}
        &= -6\pi\mu a_{\mathrm{eq}}v_i
        -2\rho_w a_j a_k |v_i|v_i, \\
        a_{\mathrm{eq}}&=\frac{a_x+a_y+a_z}{3},
    \end{aligned}
    \label{eq:passive_fluid_resistance}
\end{equation}
where $\mu$ is the dynamic viscosity and $v_i$ is the component
of the body's velocity relative to the ambient water.
The indices $i$, $j$, and $k$ denote distinct coordinate directions.
The quantities $a_x$, $a_y$, and $a_z$ are the half-dimensions
of the equivalent inertia box derived from the body's mass
and inertia. The two force terms represent linear viscous
resistance and quadratic drag, respectively.

The docking velocity command (Fig.~\ref{fig:water}(b)) is
\begin{equation}
    \mathbf{u}_w
    =
    \operatorname{sat}\left(
        \mathbf{R}_z(\psi)\mathbf{u}_b+\mathbf{v}_c
    \right),
    \label{eq:docking_current_disturbance}
\end{equation}
where $\mathbf{u}_b$ is the body-frame translational velocity
command, $\mathbf{R}_z(\psi)$ transforms it into the world frame,
and $\mathbf{v}_c$ is the prescribed world-frame velocity bias.
The black arrow denotes the sum before component-wise limiting.
This kinematic disturbance model supports docking evaluation
under prescribed motion disturbances without resolving
the surrounding flow field.

\subsubsection{Visual Environment}

Underwater attenuation and backscatter alter the color and contrast
of the images used for nodule detection \citep{akkaynak2018}.
Model-based restoration in Sea-Thru \citep{seathru2019} and learned
image generation in WaterGAN \citep{watergan2018} address water effects
in image processing. Here, a simplified depth-dependent transformation
of the rendered images provides controllable visual conditions for
the perception input.

\begin{figure}[!htbp]
    \centering
    \includegraphics[width=\linewidth]{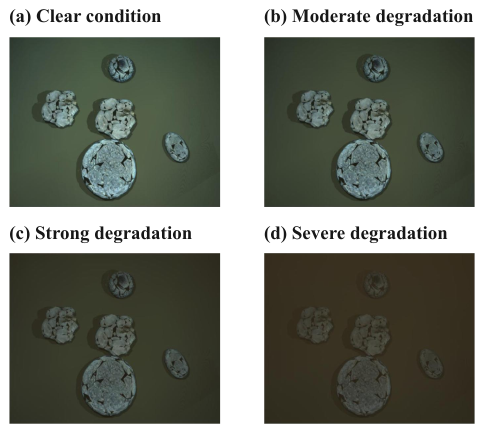}
    \caption{Illustrative visibility variations in the same nodule
    scene: (a) clear condition, (b) moderate degradation, (c) strong
    degradation, and (d) severe degradation. Nodule arrangement and
    viewpoint are unchanged across panels.}
    \label{fig:visibility}
\end{figure}

Figure~\ref{fig:visibility}(a--d) shows increasing image degradation
for the same nodule scene and viewpoint.
These visual effects are produced by applying depth-dependent
attenuation and color blending to the rendered images:
\begin{equation}
    I_c(\mathbf{x})
    =
    [1-\alpha(\mathbf{x})]\,
    I_{0,c}(\mathbf{x})
    \exp[-\beta_c d(\mathbf{x})]
    +\alpha(\mathbf{x})B_c,
    \label{eq:underwater_visual_degradation}
\end{equation}
where $\mathbf{x}$ denotes an image location, $I_{0,c}$ and $I_c$ are
the input and processed intensities in color channel $c$,
$d(\mathbf{x})$ is the rendered depth, $\beta_c$ is the attenuation
coefficient, $B_c$ is the prescribed haze color, and
$\alpha(\mathbf{x})\in[0,1]$ is a depth-dependent blending weight.
These settings provide controllable visual degradation without
representing sediment concentration or plume transport.

\subsection{Tracked-Collector System Modeling}
\label{subsec:centralized_modeling}

The collector model links prescribed collector-head motion to jet-driven
nodule pickup and local transport. A simplified jet field supplies the
forces used to determine nodule detachment and subsequent motion;
capture criteria govern admission to a finite transport buffer.
The hydraulic collection model is motivated by studies of
Coand\u{a}-effect-based collectors \citep{alhaddad2023,jia2024coarse}.
The task layer updates the collector-head pose and collection states,
while MuJoCo computes nodule motion and contact interactions. The model
represents near-seabed collection and local transport; track traction,
sediment deformation, and deep-riser lifting are outside its scope.

\subsubsection{Collector-Head Motion}

The collector head follows a prescribed serpentine coverage route,
with adjacent scanning lanes connected by lateral transitions.
Motion along each straight segment includes acceleration, cruising,
and deceleration, subject to prescribed translational speed and
acceleration limits. Before entering the next segment, the head
changes its heading under prescribed angular-velocity and
angular-acceleration limits.

The jet operates during scanning, including deceleration before a
buffer-related stop, and is disabled during turns, inter-lane
transitions, and stationary buffer waits. On uneven terrain, the head height is updated using the maximum seabed elevation within its
footprint and a prescribed clearance. 
\subsubsection{Simplified Jet Action}
\label{subsubsec:jet}
A collector-local frame is defined with its $x$-axis pointing forward,
$y$-axis spanning the collection width, and $z$-axis pointing upward.
The near-bed jet region has length $L_j$, width $W_j$, and effective
depth $H_j$. The reference jet speed $U_0$ sets the magnitude of
the prescribed velocity field.

Classical free-jet and curved-wall-jet studies provide background
on jet spreading and mean velocity distributions
\citep{hussein1994jet,neuendorf1999walljet}.
Here, a Gaussian-type velocity profile is prescribed as
\begin{equation}
    u_j(x,y,d)
    =
    \frac{U_0}{S(x)}
    \exp\left[
        -\frac{y^2}{2b_y^2(x)}
        -\frac{d^2}{2b_z^2(x)}
    \right],
    \label{eq:centralized_jet_profile}
\end{equation}
where $S(x)=1+2k(x+L_j/2)/W_j$ is the spreading factor,
and $k$ is an empirical spreading coefficient.
The profile widths are $b_y(x)=W_jS(x)/2$ and
$b_z(x)=H_j/2+k(x+L_j/2)$.
The distance $d$ is the absolute normal distance from the nodule
center to the nozzle reference plane.

For near-bed interaction, the jet speed is set to zero outside
$|x|\leq L_j/2$, $|y|\leq W_j/2$, and $d\leq H_j$.
For detached nodules inside the collection channel, the distance
used in the profile is capped at $H_j$ to extend the prescribed
transport action into the channel.

The assumed jet direction and relative velocity are
\begin{equation}
    \mathbf{e}_j
    =
    \mathbf{R}_c
    \begin{bmatrix}
        -\sqrt{1-\chi^2}\\
        0\\
        \chi
    \end{bmatrix},
    \qquad
    \mathbf{u}_{\mathrm{rel}}
    =
    u_j\mathbf{e}_j-\mathbf{v}_n,
    \label{eq:centralized_jet_direction}
\end{equation}
where $\mathbf{R}_c$ transforms collector-local vectors into the
simulation frame, $\chi$ is the prescribed normal component of the
jet direction, and $\mathbf{v}_n$ is the nodule velocity
in the same frame.

The jet force is approximated using a quadratic drag form
\citep{haider1989drag,holzer2008drag}:
\begin{equation}
    \mathbf{F}_j
    =
    \begin{cases}
        \displaystyle
        \frac{1}{2}\rho_w C_D A_n
        \|\mathbf{u}_{\mathrm{rel}}\|
        \mathbf{u}_{\mathrm{rel}},
        & u_j>0,\\
        \mathbf{0}, & u_j=0,
    \end{cases}
    \label{eq:centralized_jet_force}
\end{equation}
where $C_D$ is the prescribed effective drag coefficient and
$A_n=\pi r_n^2$ is the effective projected area defined using
the radius $r_n$ adopted for the force approximation.
This force acts in addition to the effective gravity and passive
fluid resistance described in
Section~\ref{subsec:underwater_environment}.
The prescribed velocity profile and direction define the reduced-order
jet field used in the detachment and capture model below.

\subsubsection{Nodule Detachment, Capture, and Transport}

Hydraulic pickup experiments show that incipient particle motion
depends on hydrodynamic forcing, particle properties, and collection
geometry \citep{zhao2018suction,zhang2021critical}. Related studies have
also examined particle migration at critical positions in
Coand\u{a}-effect-based collectors \citep{su2024critical}.
The model separates detachment from capture: a nodule must first be
released from the seabed, then satisfy entrainment and intake conditions
before its mass enters the transport buffer.
Each nodule is initially attached to a seabed anchor through a weld
constraint. Let
$W'=(\rho_n-\rho_w)V_ng$ denote its submerged effective weight.
The actual-force release threshold and the nominal-force
qualification threshold are
\begin{equation}
    \begin{aligned}
        F_{\mathrm{rel}}
        &=W'\cos\theta+F_{\mathrm{adh}}+F_{\mathrm{margin}},\\
        F_{\mathrm{q}}
        &=F_{\mathrm{rel}}+\mu_q W'\cos\theta,
    \end{aligned}
    \label{eq:centralized_release_thresholds}
\end{equation}
where $\theta$ is the prescribed reference seabed inclination,
$F_{\mathrm{adh}}$ is an assumed attachment force,
$F_{\mathrm{margin}}$ is an additional force margin, and $\mu_q$
is an empirical qualification coefficient.

The actual and nominal normal jet forces are
\begin{equation}
    F_{j,n}=\mathbf{F}_j\cdot\mathbf{n}_c,
    \qquad
    \widehat{F}_{j,n}
    =
    \frac{1}{2}\rho_w C_D A_nu_j^2\chi,
    \label{eq:centralized_normal_forces}
\end{equation}
where $\mathbf{n}_c$ is the collector-local normal expressed in
the simulation frame. The actual force is evaluated from the relative
jet--nodule velocity in Eq.~\eqref{eq:centralized_jet_force}, while the
nominal force depends on the prescribed jet speed and direction.
The former is compared with $F_{\mathrm{rel}}$ and the latter with
$F_{\mathrm{q}}$. Each force must exceed its corresponding threshold
continuously for the prescribed release qualification duration.
The two qualifications are tracked independently and retained once
obtained; the weld constraint is released when both have been obtained.
The duration condition is motivated by moving-collector experiments
in which sufficient forcing did not always produce pickup when the
available particle response time was too short \citep{alhaddad2023}.

After release, nodule motion continues under the applied forces
and contact interactions. Entrainment qualification requires the
nominal normal force to remain at or above $F_{\mathrm{q}}$
continuously for a prescribed duration while the jet is active
and the nodule remains within the intake envelope. Once obtained,
this qualification is retained.

Entrainment qualification enables the capture check. A detached and
qualified nodule is counted as captured only while the jet is active and
\begin{equation}
    x_n\leq-d_{\mathrm{cap}},
    \qquad
    \mathbf{p}_{n,c}\in\Omega_{\mathrm{cap}},
    \qquad
    M_{\mathrm{buf}}+m_n\leq M_{\max},
    \label{eq:centralized_capture_conditions}
\end{equation}
where $\mathbf{p}_{n,c}$ is the nodule position in the collector-local
frame, $x_n$ is its longitudinal component, $d_{\mathrm{cap}}$ is the
capture-plane offset, $\Omega_{\mathrm{cap}}$ is the prescribed
capture envelope, and $M_{\mathrm{buf}}$ and $M_{\max}$ are the current
buffer mass and buffer capacity, respectively. Nodule clearance is
recorded separately; any additional clearance gate is specified in
the corresponding experimental configuration. At capture, the nodule
is counted once, its mass is added to the buffer, and its identifier
is excluded from subsequent collection queries.

The buffered mass is transferred to a local outlet at a bounded
mass-flow rate. The collector decelerates and
waits when buffer occupancy reaches the stopping threshold, and
resumes after occupancy falls below the recovery threshold.
For an initially empty buffer, the accounting satisfies
\begin{equation}
    M_{\mathrm{cap}}(t)
    =
    M_{\mathrm{out}}(t)+M_{\mathrm{buf}}(t),
    \label{eq:centralized_mass_balance}
\end{equation}
where $M_{\mathrm{cap}}$ and $M_{\mathrm{out}}$ are cumulative captured
and local-outlet masses. Capture increases the collected inventory,
whereas outlet transfer reduces buffer occupancy and increases the
transported mass. Remaining buffered material is drained after route
completion, with the local outlet defining the transport accounting
boundary.

\subsection{Distributed Collection System Modeling}
\label{subsec:distributed_modeling}

\begin{figure}[!htbp]
\centering
\includegraphics[width=\linewidth]{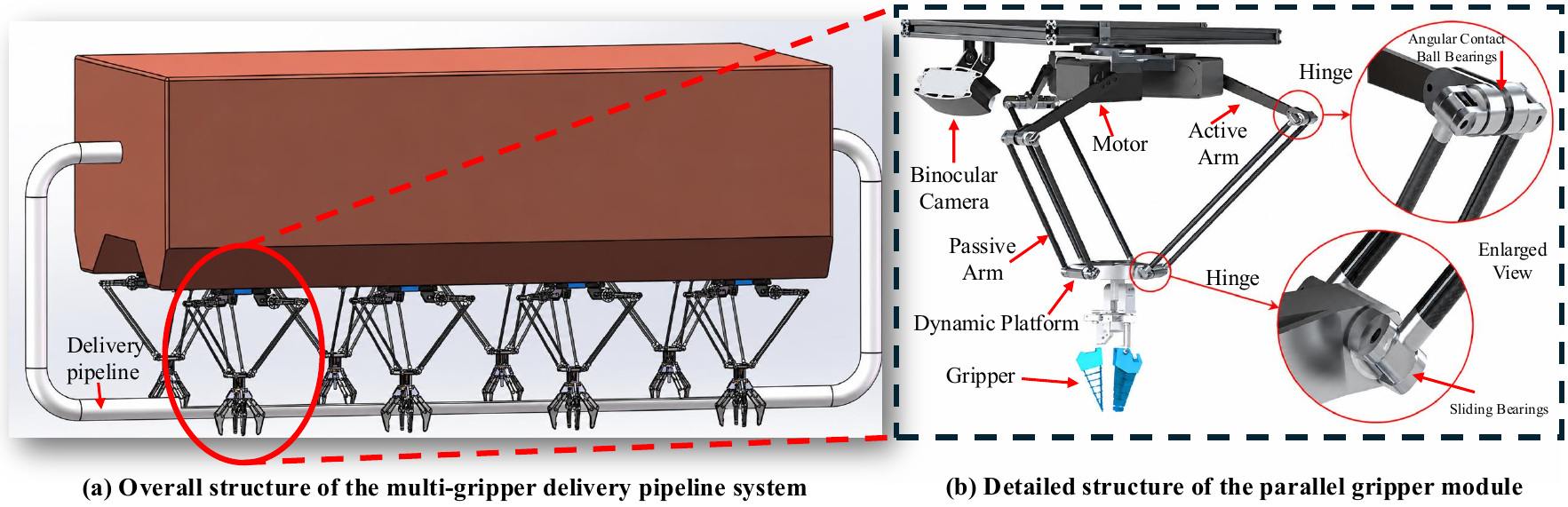}
\caption{Structure of the proposed multi-gripper collection module. (a) Overall arrangement of multiple parallel gripper units along the collection channel. (b) Detailed structure of a single parallel gripper unit.}
\label{fig:parallel_module}
\end{figure}

The distributed system comprises AUV-based collection units and a
transfer station (Fig.~\ref{fig:comparison}). Each unit carries Delta
manipulators and grippers, arranged as illustrated in
Fig.~\ref{fig:parallel_module}. The task sequence connects nodule
perception and localization to manipulator-driven collection,
followed by return, docking, and payload transfer.
The models below specify how observations become motion targets and
how task outcomes enter collection and delivery accounting.
The four-AUV configuration and its target-assignment procedure are
given in Section~\ref{subsec:distributed_settings}.

\subsubsection{Nodule Perception and Localization}

The perception pipeline uses rendered RGB images for target detection
and corresponding depth observations for three-dimensional localization.
Depending on the detector, each candidate is represented by a bounding
box or segmentation mask and an associated confidence score.
Candidates are filtered according to the configured confidence,
image-region, and spatial criteria before target selection.

For a representative target pixel $(u,v)$ with valid metric depth $d$,
the corresponding point in an optical camera frame is
\begin{equation}
    \mathbf{p}_C
    =
    d\mathbf{K}^{-1}
    \begin{bmatrix}
        u\\v\\1
    \end{bmatrix},
    \qquad
    \mathbf{K}
    =
    \begin{bmatrix}
        f_x & 0 & c_x\\
        0 & f_y & c_y\\
        0 & 0 & 1
    \end{bmatrix},
    \label{eq:distributed_backprojection}
\end{equation}
where $f_x$ and $f_y$ are the focal lengths and $(c_x,c_y)$ is the
principal point. The target pixel is obtained from the detection
representation, using the mask centroid when available.

The localized point is transformed into the simulation frame as
\begin{equation}
    \widehat{\mathbf{p}}_S
    =
    \mathbf{R}_{SC}\mathbf{p}_C+\mathbf{t}_{SC},
    \label{eq:distributed_target_transform}
\end{equation}
where $\mathbf{R}_{SC}$ and $\mathbf{t}_{SC}$ describe the camera pose
using the same optical-axis convention as
Eq.~\eqref{eq:distributed_backprojection}.
The localized point provides a target reference for manipulation.
The desired moving-platform position accounts for the configured
approach height and gripper geometry, and is passed to the
inverse-kinematics calculation to determine whether the target is
reachable. Detection and localization therefore supply candidate
targets for the motion model below.

All detectors compared within a collection benchmark use the same
downstream localization and manipulation procedure. The benchmark results are reported in Section~\ref{subsec:detector_collection_benchmark}.

\subsubsection{Manipulator and Gripper Motion}
\label{subsubsec:manipulator_motion}

\begin{figure}[!htbp]
\centering
\includegraphics[width=0.6\linewidth]{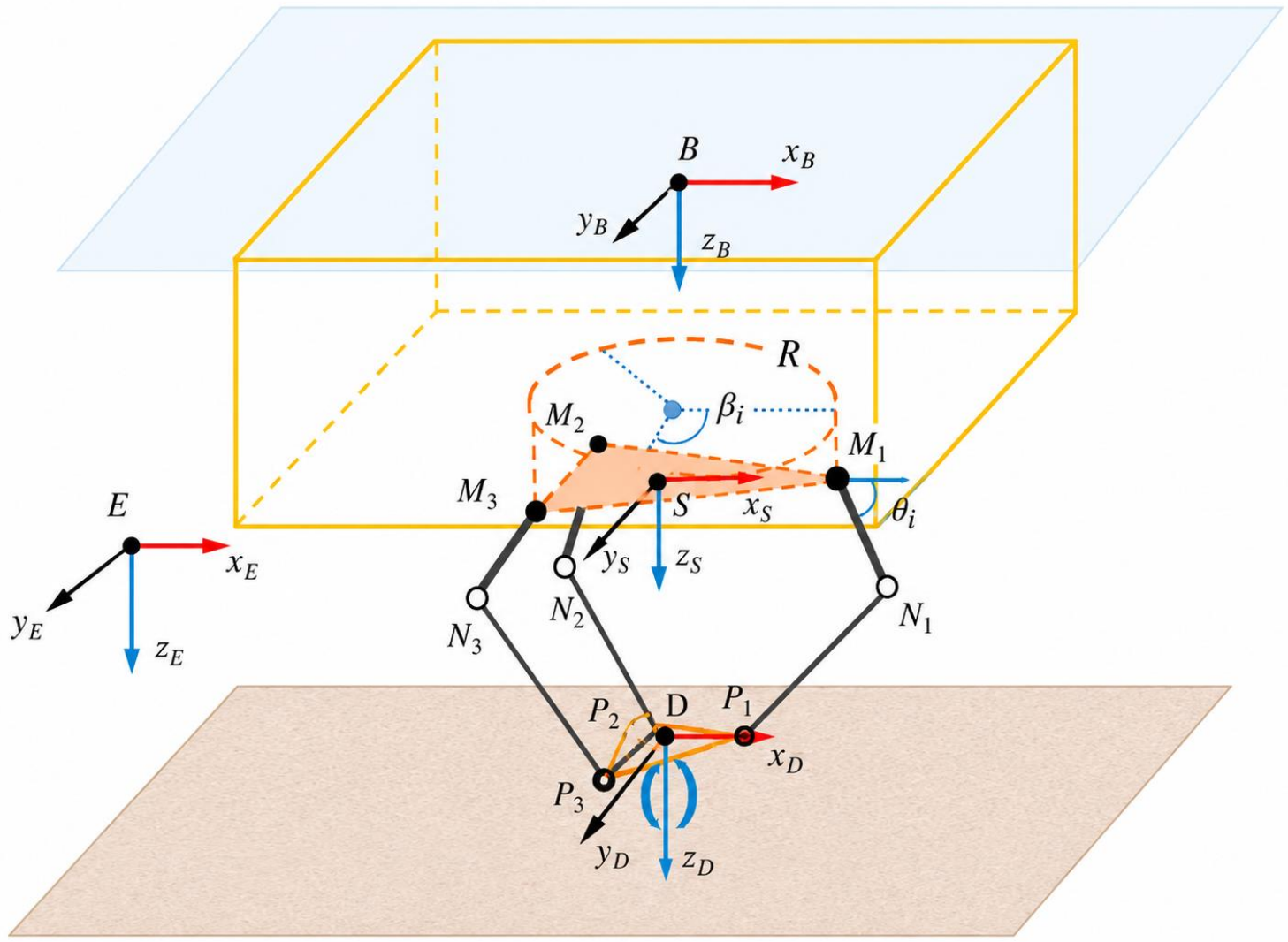}
\caption{Simplified inverse-kinematics model of the Delta parallel manipulator for grasp planning.}
\label{fig:delta_kinematics}
\end{figure}

Each collection module consists of a fixed platform, three actuated
branches, passive linkage pairs, a moving platform, and a terminal
gripper. The module structure and kinematic arrangement are illustrated
in Figs.~\ref{fig:parallel_module} and~\ref{fig:delta_kinematics}.
Under the translational Delta approximation, the moving-platform
orientation is fixed, and its desired position determines the three
actuated joint angles.

For branch $i$, let $\mathbf{B}_i$ be the motor pivot position,
$\mathbf{n}_i$ the rotation-axis unit vector, and $\mathbf{d}_i$ the
active-arm vector in the reference configuration.
The elbow position is
\begin{equation}
    \mathbf{E}_i(\theta_i)
    =
    \mathbf{B}_i+
    \mathbf{R}(\mathbf{n}_i,\theta_i)\mathbf{d}_i,
    \qquad i=1,2,3,
    \label{eq:distributed_delta_elbow}
\end{equation}
where $\mathbf{R}(\mathbf{n}_i,\theta_i)$ denotes rotation about
$\mathbf{n}_i$. For a desired moving-platform position $\mathbf{p}_D$,
the corresponding platform attachment point is
\begin{equation}
    \mathbf{T}_i
    =
    \mathbf{p}_D+\mathbf{R}_D\mathbf{r}_i,
    \label{eq:distributed_delta_attachment}
\end{equation}
where $\mathbf{r}_i$ is the attachment offset in the moving-platform
frame and $\mathbf{R}_D$ is its fixed orientation.
The passive-arm length constraint is
\begin{equation}
    \left\|
        \mathbf{B}_i+
        \mathbf{R}(\mathbf{n}_i,\theta_i)\mathbf{d}_i
        -
        \left(\mathbf{p}_D+\mathbf{R}_D\mathbf{r}_i\right)
    \right\|^2
    =
    L_{2,i}^{\,2},
    \label{eq:distributed_delta_constraint}
\end{equation}
where $L_{2,i}$ is the passive-arm length.

The geometric parameters are extracted from the reference model
configuration, and the branch constraints are solved analytically.
Candidate solutions are checked against joint limits, and the solution
closest to the previous joint angle is selected. A target without
admissible solutions for all three branches is classified as
kinematically unreachable. Each manipulator is solved independently
within the multi-arm assembly.

The gripper uses one actuated input and coupled input hinges:
\begin{equation}
    q_{g,1}=q_{g,2}=q_{g,3}=q_{g,4}=q_g.
    \label{eq:distributed_gripper_coupling}
\end{equation}
The remaining linkage motion is determined by the closed-loop
connection constraints. Equation~\eqref{eq:distributed_gripper_coupling}
applies to the coupled input hinges rather than all passive joints.

Joint commands are connected using cubic interpolation:
\begin{equation}
    \mathbf{q}_{\mathrm{cmd}}(s)
    =
    \mathbf{q}_0+
    (3s^2-2s^3)(\mathbf{q}_1-\mathbf{q}_0),
    \qquad s\in[0,1],
    \label{eq:distributed_joint_interpolation}
\end{equation}
where $\mathbf{q}_0$ and $\mathbf{q}_1$ are the initial and target
commands. The collection sequence comprises opening, approaching,
closing, lifting, and settling. Position actuators track the commands,
while MuJoCo computes linkage constraints and nodule--gripper contact.
A grasp is considered successful if, after the settling phase,
the target nodule has been lifted by at least 0.04~m relative
to its settled initial position and remains in contact with
at least two fingers of the assigned gripper.
Only a successful grasp updates the target nodule's collection
record and removes its active representation. Section~\ref{subsec:detector_collection_benchmark}
reports the perception-to-collection outcomes, and
Section~\ref{subsec:distributed_settings} specifies how collection
records are aggregated for the four-AUV mission estimate.

\subsubsection{Docking and Delivery}
\label{subsec:docking_delivery}
Docking connects the collection task to payload delivery at the
transfer station. After collection, the AUV returns with its onboard
payload and aligns with the station entrance before unloading.
The model represents the approach geometry and terminal alignment
required for docking \citep{yazdani2020}, using a
four-degree-of-freedom AUV state:
\begin{equation}
    \boldsymbol{\eta}
    =
    \begin{bmatrix}
        x & y & z & \psi
    \end{bmatrix}^{\mathsf T},
    \label{eq:distributed_docking_state}
\end{equation}
where $(x,y,z)$ is the vehicle position and $\psi$ is its heading.
Roll and pitch are constrained. A staged proportional controller
first aligns the vehicle heading while holding its arrival position,
then guides the vehicle toward the docking interface through
a pre-docking waypoint and a reduced-speed final approach.
Translational-velocity and yaw-rate commands are executed through
velocity actuators.

For a docking target position $\mathbf{p}_d$ and heading $\psi_d$,
the terminal errors are
\begin{equation}
    e_p=\|\mathbf{p}-\mathbf{p}_d\|,
    \qquad
    e_\psi=
    \left|
        \operatorname{wrap}_{[-\pi,\pi)}(\psi-\psi_d)
    \right|.
    \label{eq:distributed_docking_errors}
\end{equation}
Docking is successful when
\begin{equation}
    e_p\leq\varepsilon_p,
    \qquad
    e_\psi\leq\varepsilon_\psi,
    \qquad
    \|\mathbf{v}\|\leq\varepsilon_v,
    \label{eq:distributed_docking_success}
\end{equation}
where $\mathbf{v}$ is the actual translational velocity, and
$\varepsilon_p$, $\varepsilon_\psi$, and $\varepsilon_v$ are the
position, heading, and speed tolerances. An attempt terminates when
these conditions are met or the prescribed time limit is reached.
Docking duration is defined from activation of the docking controller
to termination of the attempt; return travel precedes this interval.
An attempt that reaches the time limit without satisfying
Eq.~\eqref{eq:distributed_docking_success} is classified as incomplete.

Successful docking enables unloading, represented by a logical
payload transfer with a prescribed duration. At the end of this stage,
the onboard payload is credited to the transfer station and the
delivery cycle is complete. This transfer changes the payload location
without increasing the mass already counted as collected. The
four-AUV scenario uses a 10~s unloading duration, as specified in
Section~\ref{subsec:distributed_settings}.

\subsection{Common Experimental Settings}
\label{sec:exp:setup}

\begin{figure}[!htbp]
\centering
\includegraphics[width=\linewidth]{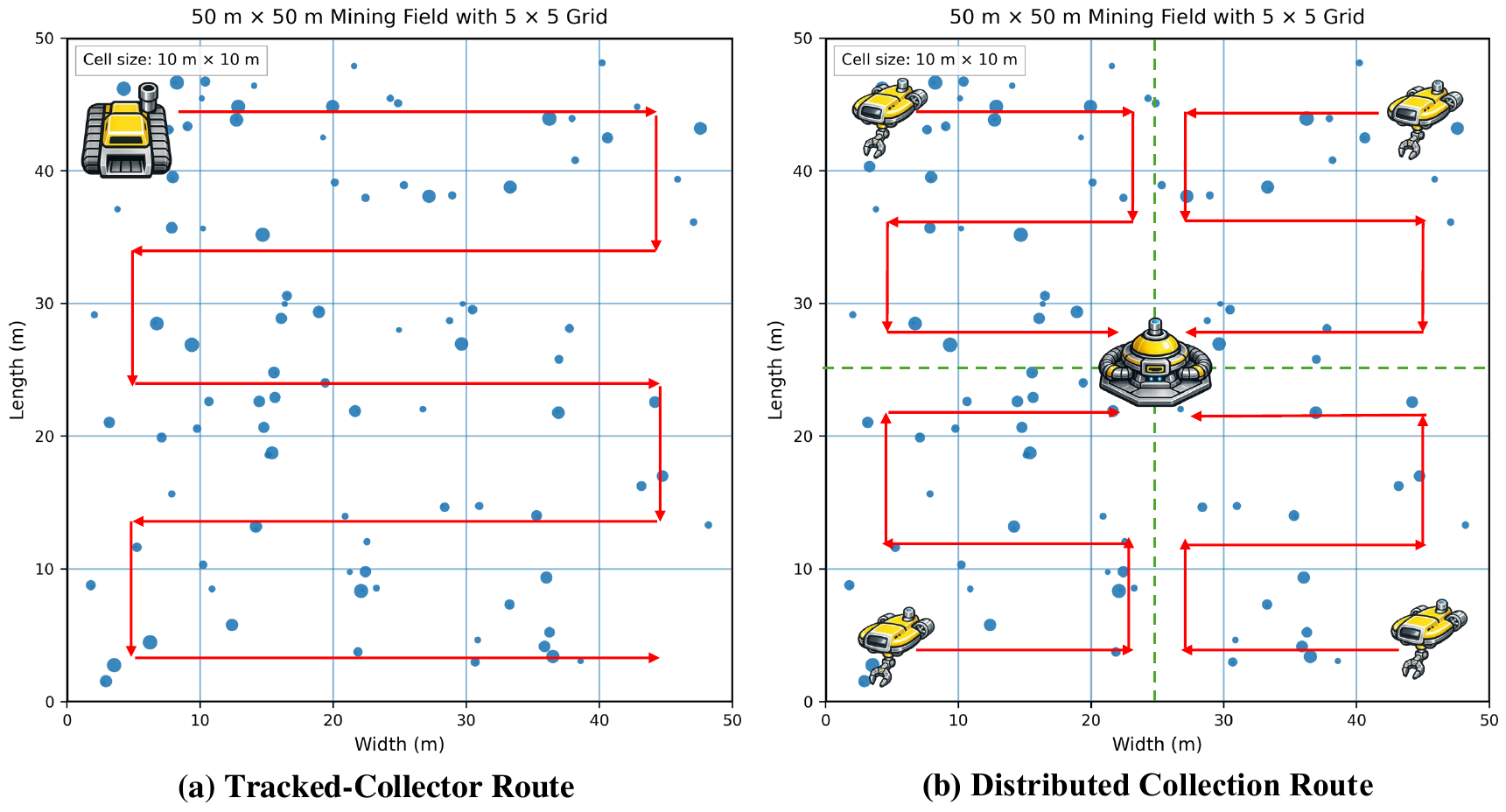}
\caption{Comparison of representative collection routes in the 50 m $\times$ 50 m mining field. (a) The tracked-collector route uses a single crawler-type collector to sweep the field sequentially. (b) The distributed collection route divides the mining field into sub-regions, where multiple AUVs collect nodules in parallel and deliver them to a central transfer station. The blue dots denote polymetallic nodules, and the red arrows indicate the planned collection trajectories.}
\label{fig:collection_routes}
\end{figure}

The collection case studies use a common $50\times50$~m target field
and predefined coverage routes (Fig.~\ref{fig:collection_routes}).
The tracked collector scans the field sequentially along a serpentine
route. The distributed case assigns separate operating partitions
to the AUVs, with collection followed by return to the transfer station.

Terrain, nodule inventory, equipment parameters, and operating settings
are specified with each case in Sections~\ref{sec:experiments}
and~\ref{sec:exp:system}. The normal-operation system comparison in
Section~\ref{sec:system_normal} uses the same flat-field realization
for the tracked-collector simulation and the distributed mission estimate.
Comparisons within a task follow the common evaluation protocol in
Section~\ref{subsec:evaluation_protocol}.
Water density is $1025~\mathrm{kg/m^3}$, and dynamic viscosity is
$0.00105~\mathrm{Pa\,s}$ for collection and
$0.001~\mathrm{Pa\,s}$ for docking.

The case studies report mass recovery and throughput for the stated
collection stages, followed by completion time and production rate
over each system's full mission. The task models above define the
capture and delivery events underlying these quantities; their
inventory references, time windows, and numerical settings are given
with the corresponding experiments.

\section{Verification of Robot-Centric Streaming}
\label{sec:streaming_validation}

Streaming must preserve collection history when objects leave and re-enter the active scene. To check this requirement, full-scene and streaming execution are compared on identical fields and trajectories under an idealized deterministic capture rule. Returns to partially and fully depleted regions test whether unloading, readmission, and coordinate updates introduce duplicate collection or restore harvested nodules. A second set of paired MuJoCo runs measures peak process working-set memory over three field sizes using the same object representation in both modes.

\subsection{Verification Setup}
\label{subsec:streaming_validation_setup}

The collection-consistency test uses a
$50~\mathrm{m}\times50~\mathrm{m}$ field. A reference
inventory is obtained by enumerating all spatial cells and retaining
nodules whose centers lie within
$[-25,25)\times[-25,25)~\mathrm{m}$. The cell size is
$0.5~\mathrm{m}$, and the base number-density parameter is
$3.3~\mathrm{m}^{-2}$, with the generator's spatial density variation
retained. Nodule radii range from $0.04$ to $0.09~\mathrm{m}$; all
morphology labels use spherical mass proxies with density
$2000~\mathrm{kg\,m}^{-3}$. The inventory contains 11,209 nodules with
a total mass of $29{,}683.535~\mathrm{kg}$.

Two loading modes execute the same task. The full-load mode instantiates
all nodules as MuJoCo kinematic (mocap) bodies, retaining their
geometry and mass properties. The compiled
model is reused with independently reset positions and collection states
for each trajectory. The streaming mode uses the existing MuJoCo
adapter with 512 preallocated nodule slots. Its admission, eviction, and
query radii are $3$, $3.5$, and $4~\mathrm{m}$, respectively, and the
floating-origin threshold is $10~\mathrm{m}$. Local candidates are
regenerated from procedural cells, rather than loaded from the
enumerated reference inventory. A cache of at most 1024 cells avoids
repeated generation while retaining a fixed cache capacity.

\begin{figure}[!htbp]
    \centering
    \includegraphics[width=\linewidth]{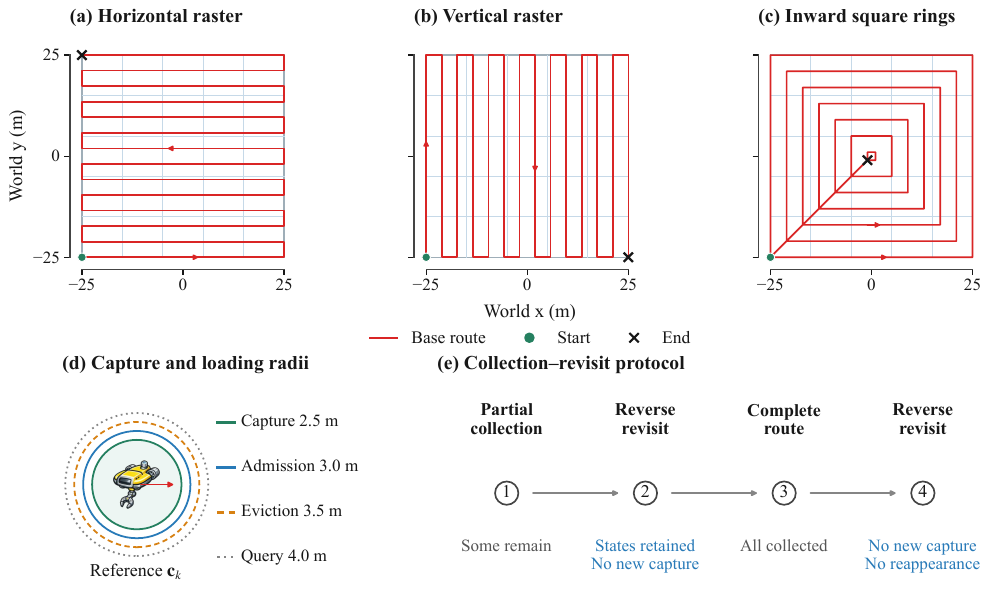}
    \caption{Idealized moving-collection protocol. (a--c) Horizontal
    raster, vertical raster, and inward square-ring trajectories in
    the $50\times50$~m field; green circles and black crosses mark the
    start and end positions. (d) Capture, admission, eviction, and
    query radii around the moving reference $\mathbf{c}_k$.
    (e) Partial collection, reverse revisit, completion of the base
    route, and a second reverse revisit. Collected states are retained
    during revisits, with no new capture in depleted regions or
    reappearance of collected nodules.}
    \label{fig:streaming_paths}
\end{figure}

At each sampled position, a nodule is collected with unit probability
when its center lies within a horizontal disk of radius
$r_{\mathrm{cap}}=2.5~\mathrm{m}$ around the moving reference point
$\mathbf{c}_k$ (Fig.~\ref{fig:streaming_paths}(d)).
The captured body is immediately removed from the operational scene,
and its identifier is retained to exclude it from subsequent loading.
The capture disk lies strictly inside the admission region; therefore,
loading alone does not imply collection. Capture decisions use the
loaded MuJoCo positions, and captured masses are read from the
corresponding body properties. Uncollected nodules remain at their
initial positions. 

Three base trajectories are used: horizontal raster, vertical raster,
and inward square rings (Fig.~\ref{fig:streaming_paths}(a--c)). The raster
trajectories have 14 scan lines spaced approximately
$3.846~\mathrm{m}$ apart, and successive square rings are separated by
$4~\mathrm{m}$. Their sampled positions are at most $2~\mathrm{m}$
apart, giving 377, 377, and 383 base positions. Each trajectory follows
the four stages in Fig.~\ref{fig:streaming_paths}(e): partial collection
through approximately 15\% of the base updates, a reverse revisit to
the start, completion of the base trajectory from its second position,
and a final reverse revisit of the complete trajectory.
Thus, both modes revisit partially and fully
depleted regions at the same sampled positions. The augmented
sequences contain 865, 865, and 879 updates, with travel distances of
$1723.385$, $1723.385$, and $1751.882~\mathrm{m}$, respectively.
Pool bindings, coordinate offsets, and collected-ID records are
initialized independently for each streaming run.

\subsection{Resource and Collection-State Consistency}
\label{subsec:streaming_consistency}

Let $\mathcal{I}_0$ denote the reference identifiers and
$\mathcal{A}^{m,-}_k$ the active identifiers immediately before
capture at update~$k$, where
$m\in\{\mathrm{full},\mathrm{stream}\}$. For loaded world position
$\widetilde{\mathbf p}^{m}_{i,k}$ and reference-point position
$\mathbf c_k$, the capture set is
\begin{equation}
    \mathcal{H}^{m}_k =
    \left\{i\in\mathcal{A}^{m,-}_k:
    \left\|\Pi_{xy}\left(
    \widetilde{\mathbf p}^{m}_{i,k}-\mathbf c_k\right)\right\|_2
    \leq r_{\mathrm{cap}}\right\},
    \label{eq:streaming_capture_set}
\end{equation}
where $\Pi_{xy}$ selects the horizontal components. Starting with
$\mathcal{C}^{m}_{-1}=\varnothing$, the collected set and mass are
\begin{equation}
    \mathcal{C}^{m}_k=\mathcal{C}^{m}_{k-1}\cup\mathcal{H}^{m}_k,
    \qquad
    M^{m}_{\mathrm{col},k}=
    \sum_{i\in\mathcal{C}^{m}_k}\widetilde m^{m}_i,
    \label{eq:streaming_visited_inventory}
\end{equation}
where $\widetilde m^{m}_i$ is the loaded body mass at capture.
An independent reference calculation applies the same geometric rule
to the complete initial inventory while maintaining its own collected
set. Each mode's capture identifiers are checked against this reference
at every update.

Agreement requires identical capture identifiers and update indices
between modes, as well as
\begin{equation}
    \begin{aligned}
    \mathcal{C}^{\mathrm{full}}_{\mathrm{end}}
    =\mathcal{C}^{\mathrm{stream}}_{\mathrm{end}}
    &=\mathcal{I}_0, \\
    M^{\mathrm{full}}_{\mathrm{col,end}}
    =M^{\mathrm{stream}}_{\mathrm{col,end}}&=M_0,
    \end{aligned}
    \label{eq:streaming_inventory_agreement}
\end{equation}
where $M_0=\sum_{i\in\mathcal{I}_0}m_i$.
Previously collected identifiers must not reappear in the active set
or in later capture events, and captured slots must become inactive
immediately. These checks supplement mass accounting: deduplicating
mass by identifier alone could otherwise hide reloaded objects.
Eligible admissions, loaded dimensions and masses, reconstructed world
positions, and the balance between collected and remaining inventory
are also checked at each update. The acceptance tolerances for
cumulative mass differences and reconstructed positions are
$10^{-8}~\mathrm{kg}$ and $10^{-8}~\mathrm{m}$, respectively.

All three trajectories produced identical capture-identifier sequences
and cumulative count and mass histories in the two modes. Each mode
collected all 11,209 nodules, yielding $29.683535~\mathrm{t}$ after
rounding. The maximum measured difference between the two mass curves
was zero. No duplicate capture, reappearance of collected identifiers,
or missed eligible admission was recorded, and neither reverse-revisit
phase produced additional capture. All update-wise capture sets also
agreed with the independently computed reference.

\begin{table}[!htbp]
    \centering
    \caption{Streaming activity during the three augmented collection
    sequences. Both modes collected all 11,209 nodules
    ($29.683535~\mathrm{t}$), with identical update-wise capture
    identifiers and zero measured mass-curve difference. Unloads
    exclude removal caused by successful collection; readmissions
    concern previously loaded, uncollected nodules.}
    \label{tab:streaming_traversal_results}
    {\small
    \setlength{\tabcolsep}{4pt}
    \begin{tabular}{lrrrrr}
        \toprule
        Trajectory & Updates & Peak active & Unloads & Readmissions & Rebases \\
        \midrule
        Horizontal raster & 865 & 74 & 1,714 & 1,714 & 129 \\
        Vertical raster & 865 & 78 & 1,639 & 1,639 & 129 \\
        Inward square rings & 879 & 75 & 1,958 & 1,958 & 131 \\
        \bottomrule
    \end{tabular}}
\end{table}

\begin{figure}[!htbp]
    \centering
    \includegraphics[width=\linewidth]{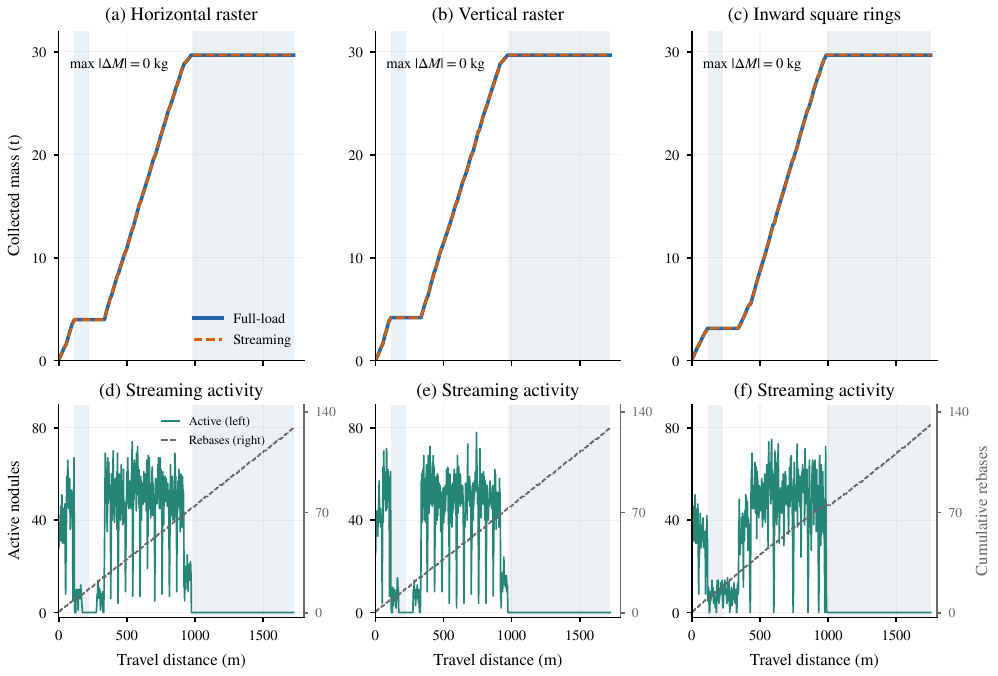}
    \caption{Results of idealized moving collection. Upper panels
    compare the cumulative collected mass in full-load and streaming
    modes; the curves coincide for each trajectory. Shading marks
    returns to partially and fully depleted regions. Lower panels
    show the streaming population immediately before capture and the
    cumulative origin-update count on the right axis. }
    \label{fig:streaming_mass_consistency}
\end{figure}

The cumulative collected-mass histories and scene-management activity
are shown in Fig.~\ref{fig:streaming_mass_consistency}.
Peak active populations were 74, 78, and 75 nodules. Unloading and
readmission of uncollected objects occurred repeatedly, while 129,
129, and 131 origin updates were triggered
(Table~\ref{tab:streaming_traversal_results}). The maximum
world-position discrepancy was $9.04\times10^{-16}~\mathrm{m}$, and
the maximum mass-balance residual was
$3.64\times10^{-12}~\mathrm{kg}$.

To check whether the state-consistency checks detect errors, a separate 457-nodule case deliberately cleared the persistent collected-ID record while retaining immediate removal. The checks detected object reappearance and duplicate-capture events even though the final unique-ID mass error remained zero. This negative control demonstrates that the checks can identify state errors that final mass agreement alone would miss.

The repeated unloads, readmissions, and origin updates exercise the scene changes that could otherwise interrupt collection history. Agreement at every update supports consistent resource accounting through these changes under the prescribed capture rule.

\subsection{Memory Scaling}
\label{subsec:streaming_memory}
\label{subsec:streaming_performance}

Memory requirements are evaluated through paired full-scene and
streaming runs in MuJoCo over mining fields of
$20\times20$, $50\times50$, and $75\times75~\mathrm{m}$.
The fields are generated using the same procedural settings across different random seeds. For each field size and seed, the full-scene and streaming configurations use an identical nodule distribution.
The full-scene configuration instantiates all nodules at
initialization, whereas the streaming configuration uses a
fixed-capacity pool of 512 slots.

Both configurations use the same MuJoCo mocap-body representation
 and the same
$64~\mathrm{MiB}$ arena setting. Collection follows the idealized
instantaneous-removal rule used in the consistency evaluation.
The horizontal raster route includes partial and depleted-field
revisits, with lane spacing not exceeding $4~\mathrm{m}$ and
path-sampling intervals not exceeding $2~\mathrm{m}$.

Peak process working-set memory is obtained from the operating
system over initialization and task execution, with external
sampling at $50~\mathrm{ms}$ intervals. This metric measures
resident process memory, including shared pages, and is reported
in MiB ($2^{20}$ bytes). Required collection-state records and the
bounded procedural cache are included, while execution logs are
written incrementally to disk. Independent reference checks are
performed after the measured runs.

\begin{table}[!htbp]
    \centering
    \small
    \setlength{\tabcolsep}{4pt}
    \caption{Peak process working-set memory for full-scene
and streaming configurations.
Values are reported as mean $\pm$ standard deviation across seeds.
Each paired comparison uses the same field realization.
Measurements include initialization and task execution.
Percentage reductions are calculated for each seed before aggregation.}
    \label{tab:streaming_memory_scaling}
     \begin{tabular}{lcccc}
    	\hline
    	Field size
    	& Mean nodule count
    	& \multicolumn{2}{c}{Peak memory (MiB)}
    	& Reduction \\
    	(m)
    	& $\bar{N}$
    	& Full-scene
    	& Streaming
    	& (\%) \\
    	\hline
    	
    	$20\times20$
    	& $1{,}798 \pm 1$
    	& $73.62 \pm 0.25$
    	& $61.21 \pm 0.18$
    	& $16.86 \pm 0.37$ \\
    	
    	$50\times50$
    	& $11{,}209 \pm 4$
    	& $165.04 \pm 0.22$
    	& $63.03 \pm 0.20$
    	& $61.81 \pm 0.13$ \\
    	
    	$75\times75$
    	& $24{,}763 \pm 8$
    	& $298.37 \pm 0.37$
    	& $66.25 \pm 0.16$
    	& $77.80 \pm 0.06$ \\
    	
    	\hline
    \end{tabular}
\end{table}

As shown in Table~\ref{tab:streaming_memory_scaling},
full-scene peak memory increases from
$73.62$ to $298.37~\mathrm{MiB}$ across the tested field sizes,
whereas streaming peak memory increases from
$61.21$ to $66.25~\mathrm{MiB}$.
The corresponding memory reduction increases from
$16.9\%$ to $77.8\%$.
For all three field sizes, the two configurations produce identical
per-update capture-ID sets and individual captured masses.
Independent checks confirm complete collection without duplicate
captures or additional captures during depleted-field revisits.

The fixed object pool limits the physical scene to a local subset of the field, accounting for the much smaller growth in measured memory. Persistent collection records and the procedural cache remain part of the process memory. The results therefore establish reduced memory growth over the tested field sizes, while the object-pool capacity remains fixed.

\section{Framework Assessment Using a Conventional Tracked Collector}
\label{sec:experiments}
\label{sec:centralized_engineering}

Following the streaming verification in Section~\ref{sec:streaming_validation},
this section assesses the engineering plausibility of the framework's
collection and local-transport outputs using a conventional tracked
collector. The publicly documented collection system of The Metals
Company (TMC) provides the engineering reference for this assessment. TMC's NORI-D program provides information on
prototype collector trials, collector configuration, resource
characteristics, and subsequent engineering design
\citep{NORI2022CollectorEIS,TMC2022AnnualReport,AMC2025NORIPFS}.
These disclosures provide a basis for specifying selected model
inputs and comparing simulated outputs with reported engineering
performance.

The assessment begins with a flat-seabed comparison against the engineering references. Single-factor experiments then examine how terrain and nodule abundance affect recovery and throughput, followed by scenarios that combine these conditions. This sequence assesses both the magnitude of the simulated outputs and their response to changes in operating conditions.

\subsection{Simulation Setup and Parameter Correspondence}
\label{subsubsec:centralized_setup}

The tracked-collector model follows the jet-driven lifting and
transport principle described for the TMC collector, with its motion,
jet-action, nodule-detachment, capture, and local-transport models
specified in Section~\ref{subsec:centralized_modeling}. The experiments use a
$50~\mathrm{m}\times50~\mathrm{m}$ mining field and a serpentine collection
route. Captured nodules enter a finite buffer and are transferred
through a capacity-constrained local outlet. Nodule assets are
prepared as described in Section~\ref{subsec:digital_assets}.

Selected model inputs are informed by TMC's public engineering
disclosures \citep{AMC2025NORIPFS}. The collection-head width
is set to $6\,\mathrm{m}$ based on the pilot collector scale,
while the collection speed of $0.4\,\mathrm{m/s}$ and target
wet-mass abundance of $17\,\mathrm{kg/m^2}$ follow the
published design basis. The nodule wet density is set to
the reported mean of $2000\,\mathrm{kg/m^3}$, and the
diameter range of $4$--$10\,\mathrm{cm}$ is reference-informed.
Mass is reported on an assumed wet-mass basis.
These inputs align the selected collector-scale, operating,
and resource parameters with the adopted TMC references.
Table~\ref{tab:centralized_inputs} lists the study-specific settings
for the prescribed jet field, release qualification, collector motion,
and local transport. The reference jet speed $U_0$ was selected through
exploratory simulations to specify the prescribed near-bed forcing.
Full-scale pumping hydraulics are not modeled.
The capture and buffer parameters are study-specific model assumptions and are held constant across the three flat-seabed baseline runs.
In collector-local coordinates, its capture envelope spans
$|x|\leq0.40$~m, $|y|\leq2.70$~m, and
$|z|\leq0.12~\mathrm{m}+r_n$, with capture requiring
$x\leq-0.15$~m. These settings specify the pickup and buffer processes
in Section~\ref{subsec:centralized_modeling}.

\begin{table}[!htbp]
\centering
\caption{Study-specific parameter settings for the tracked-collector
collection model.}
\label{tab:centralized_inputs}

\begingroup
\small
\setlength{\tabcolsep}{5pt}
\renewcommand{\arraystretch}{1.12}

\begin{tabularx}{\linewidth}{
		@{}
		>{\raggedright\arraybackslash}X
		>{\centering\arraybackslash}p{0.35\linewidth}
		@{}
	}
	\toprule
	\textbf{Parameter} & \textbf{Value} \\
	\midrule
	
	Operating area
	& $50\times50\,\mathrm{m}$ \\
	
	Effective intake dimensions
	& $5.4\times0.8\,\mathrm{m}$ \\
	
	Collector-head clearance
	& $0.04\,\mathrm{m}$ \\
	
	Lane spacing
	& $4.5\,\mathrm{m}$ \\
	
	Translational acceleration limit
	& $0.25\,\mathrm{m/s^2}$ \\
	
	Turning angular velocity limit
	& $10^\circ/\mathrm{s}$ \\
	
	Turning angular acceleration limit
	& $10^\circ/\mathrm{s^2}$ \\
	
	Reference jet speed, $U_0$
	& $2.07\,\mathrm{m/s}$ \\
	
	Jet drag coefficient, $C_D$
	& $0.8$ \\
	
	Normal component of jet direction, $\chi$
	& $0.7$ \\
	
	Jet spreading coefficient, $k$
	& $0.12$ \\
	
	Near-bed jet interaction depth, $H_j$
	& $0.04\,\mathrm{m}$ \\
	
	Attachment force, $F_{\mathrm{adh}}$
	& $0.5\,\mathrm{N}$ \\
	
	Force margin, $F_{\mathrm{margin}}$
	& $0\,\mathrm{N}$ \\
	
	Qualification coefficient, $\mu_q$
	& $0.35$ \\
	
	Release qualification duration
	& $0.20\,\mathrm{s}$ \\
	
	Entrainment qualification duration
	& $0.10\,\mathrm{s}$ \\
	
	Capture-plane offset, $d_{\mathrm{cap}}$
	& $0.15\,\mathrm{m}$ \\
	
	Buffer capacity
	& $500\,\mathrm{kg}$ \\
	
	Buffer stop / resume thresholds
	& $400 / 200\,\mathrm{kg}$ \\
	
	Local transport capacity
	& $125\,\mathrm{t/h}$ \\
	
	\bottomrule
\end{tabularx}

\endgroup
\end{table}

\subsection{Flat-Seabed Baseline Comparison}
\label{sec:centralized_baseline}

The flat-seabed baseline is used to assess the engineering
plausibility of the tracked-collector outputs produced by
the framework. TMC's 2022 test-mining area was predominantly
flat and contained mainly Type~1 nodules, providing a relevant
engineering reference \citep{AMC2025NORIPFS}. Flat-seabed simulations are conducted with random seeds 1, 7,
and 42 using identical collector parameters and operating rules.
Their mean outputs are compared with the reported collector
recovery estimate and sustained production rate.

The collector recovery efficiency, $\eta_{\mathrm{c}}$, and
field mass recovery, $\eta_{\mathrm{field}}$,
are defined as
\begin{equation}
\eta_{\mathrm{c}}
= \frac{M_{\mathrm{col}}}{M_{\mathrm{exposed}}},
\qquad
\eta_{\mathrm{field}}
= \frac{M_{\mathrm{col}}}{M_0},
\label{eq:centralized_recovery}
\end{equation}
where $M_{\mathrm{col}}$ is the captured wet mass,
$M_{\mathrm{exposed}}$ is the wet mass of unique nodules
entering the collection envelope, and $M_0$ is the initial
wet mass in the mining field. Repeated exposure of a nodule
does not increase $M_{\mathrm{exposed}}$. For the full-coverage
flat-seabed baseline, $M_{\mathrm{exposed}}\approx M_0$,
so the two recovery measures are approximately equal.
The field-level ratio is also used in the subsequent
environmental experiments.

The mean scanning-stage collection throughput is
\begin{equation}
P_{\mathrm{scan}}
= 3.6\,\frac{M_{\mathrm{col}}}{T_{\mathrm{scan}}},
\label{eq:centralized_scan_rate}
\end{equation}
where mass is expressed in kg, simulated time in s, and
throughput in wet t/h. The scanning duration,
$T_{\mathrm{scan}}$, includes acceleration, deceleration,
and buffer-related waiting within scanning phases, but
excludes turns, transitions between lanes, and final
buffer drainage. This metric therefore describes
scanning-stage collection rather than complete-task
outlet throughput.

\begin{table}[!htbp]
\centering
\caption{Flat-seabed baseline outputs and TMC engineering references.}
\label{tab:centralized_baseline}

\begingroup
\small
\setlength{\tabcolsep}{5pt}
\renewcommand{\arraystretch}{1.15}

\begin{tabularx}{\linewidth}{
    @{}
    >{\raggedright\arraybackslash}X
    >{\centering\arraybackslash}p{0.20\linewidth}
    >{\centering\arraybackslash}p{0.24\linewidth}
    @{}
}
\toprule
\textbf{Metric}
& \textbf{This study}
& \textbf{TMC reference} \\
\midrule

Collector recovery, $\eta_{\mathrm{c}}$ (\%)
& 78.93
& 84.3\textsuperscript{a} \\

Scanning throughput, $P_{\mathrm{scan}}$ (wet t/h)
& 77.70
& 86.4\textsuperscript{b} \\

\bottomrule
\end{tabularx}

\par\smallskip
\begin{minipage}{\linewidth}
\footnotesize
\textsuperscript{a}Type~1 collector recovery estimate
used in the engineering design
\citep[Table~12.6]{AMC2025NORIPFS}.
\textsuperscript{b}Maximum sustained production rate
reported for the 2022 trials
\citep{TMC2022AnnualReport}; its measurement window is
not specified in the cited disclosure.
\end{minipage}

\endgroup
\end{table}

As shown in Table~\ref{tab:centralized_baseline}, the mean
collector recovery is 78.93\%, which is 5.37 percentage
points below the TMC engineering reference. The scanning
throughput is 77.70~wet~t/h, approximately 10.1\% below
the reported maximum sustained production rate.
The simulated outputs are comparable in magnitude to the
engineering references, supporting the plausibility of the
baseline. This baseline serves as a reference for examining
the model's response to environmental changes.

\subsection{Sensitivity to Individual Environmental Factors}
\label{sec:centralized_sensitivity}

Following the flat-seabed comparison, a one-factor-at-a-time analysis examines the sensitivity of tracked-collector outputs to seabed relief amplitude, spatial correlation length, and wet-mass abundance. All cases use a $50\times50~\mathrm{m}$ field, with equipment parameters and operating strategy held constant within each series. Terrain generation follows Section~\ref{subsec:underwater_environment}.

In the relief-amplitude series, the correlation length is fixed at $L=0.5~\mathrm{m}$ and the height standard deviation is set to $\sigma_h=1$, 2, and 4~cm. In the correlation-length series, $\sigma_h=2~\mathrm{cm}$ and $L=0.25$, 0.5, and 1~m; the same white-noise realization is filtered at the different scales. The nominal $\sigma_h=2~\mathrm{cm}$, $L=0.5~\mathrm{m}$ cases in the two series use different terrain realizations and are therefore retained separately.

The abundance series uses a flat seabed with target wet-mass abundances of 15.4, 17.4, and $20.6~\mathrm{kg/m^2}$, informed by the NORI-D resource-category averages \citep[p.~88]{TMC2025AnnualReport}. The 4--10~cm nodule size-generation rule is retained, and abundance is varied through the nodule inventory.

\begin{figure}[!htbp]
    \centering
    \includegraphics[width=\linewidth]{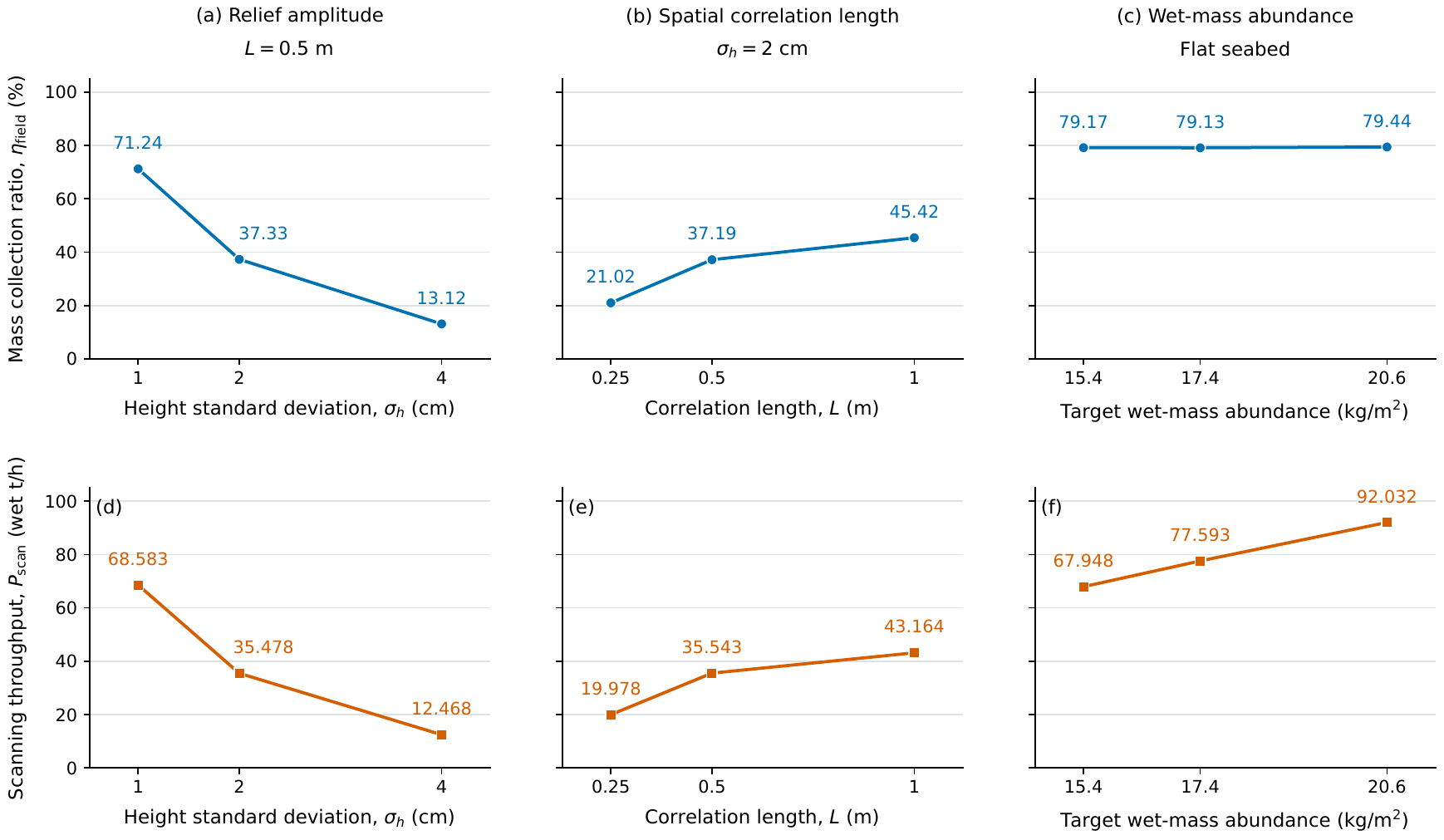}
    \caption{Sensitivity of field mass recovery and scanning throughput to seabed relief amplitude, spatial correlation length, and wet-mass abundance.}
    \label{fig:centralized_environment_sensitivity}
\end{figure}

Figure~\ref{fig:centralized_environment_sensitivity} shows the field mass recovery and scanning throughput for each parameter series. Lines connect the tested settings as visual guides. At fixed $L=0.5$~m, increasing $\sigma_h$ from 1 to 4~cm reduces $\eta_{\mathrm{field}}$ from 71.24\% to 13.12\% and $P_{\mathrm{scan}}$ from 68.583 to 12.468~wet~t/h. At fixed $\sigma_h=2$~cm, increasing $L$ from 0.25 to 1~m raises $\eta_{\mathrm{field}}$ from 21.02\% to 45.42\% and $P_{\mathrm{scan}}$ from 19.978 to 43.164~wet~t/h. Supplementary analysis of the logged runs shows corresponding changes in nodule exposure: the proportion of initial nodule mass entering the collection envelope decreases from 93.83\% to 22.29\% as $\sigma_h$ increases from 1 to 4~cm at $L=0.5$~m, and increases from 44.20\% to 72.56\% as $L$ increases from 0.25 to 1~m at $\sigma_h=2$~cm.

The exposure records help explain the recovery trends: a smaller proportion of the field inventory enters the collection envelope as the terrain becomes less favorable. One possible mechanism is the clearance rule used with the rigid collection head. Referencing head height to the highest seabed point within its footprint can leave nodules in local depressions farther from the effective jet region. Larger relief amplitudes or shorter correlation lengths may consequently reduce exposure. Experimental and numerical studies also identify collector--seabed clearance and hydraulic operating parameters as influences on pickup \citep{li2024,yang2024efficiency,yang2026optimization}, providing context for this interpretation.

For the abundance series, increasing target abundance from 15.4 to $20.6~\mathrm{kg/m^2}$ leaves the collection ratio within 79.13--79.44\%, while scanning throughput increases from 67.948 to 92.032~wet~t/h.

Within the tested ranges, terrain changes affect access to the collection envelope, whereas greater abundance increases throughput with little change in the recovered fraction. Section~\ref{sec:centralized_combined} examines the combined effects of environmental and nodule settings and relates the results to the TMC engineering references.

\subsection{Comparison across Combined Environmental Scenarios}
\label{sec:centralized_combined}

Three combined scenarios jointly vary seabed conditions
and nodule characteristics. Each scenario is evaluated
on a $50\times50\,\mathrm{m}$ field using five runs.
S1 uses nominal nodule diameters of 1--10~cm, while
S2 and S3 use 5--20~cm. The environmental settings
and mean collection ratios are summarized in
Table~\ref{tab:centralized_combined}.

\begin{table}[!htbp]
\centering
\caption{Environmental settings and mean recovery
in the combined scenarios.}
\label{tab:centralized_combined}

\begingroup
\small
\setlength{\tabcolsep}{5pt}
\renewcommand{\arraystretch}{1.15}

\begin{tabularx}{\linewidth}{@{}lXcccc@{}}
\toprule
Scenario
& Seabed
& \shortstack{Coverage\\(\%)}
& \shortstack{$\sigma_h$\\(cm)}
& \shortstack{$L$\\(m)}
& \shortstack{$\eta_{\mathrm{field}}$\\(\%)} \\
\midrule

S1 & Flat
& 55 & 0 & --
& $80.22 \pm 0.13$ \\

S2 & Random relief
& 30 & 2 & 0.50
& $15.78 \pm 0.61$ \\

S3 & Random relief
& 15 & 2 & 0.25
& $3.27 \pm 0.43$ \\

\bottomrule
\end{tabularx}

\par\smallskip
\begin{minipage}{\linewidth}
\footnotesize
Recovery values are reported as mean $\pm$ standard
deviation over five runs.
Coverage denotes the target projected-area coverage.
\end{minipage}

\endgroup
\end{table}

S1 achieves the highest recovery, while the two
random-relief scenarios produce substantially lower
values. S3 also yields lower recovery than S2,
accompanying both a shorter terrain correlation length
and lower coverage. 

This trend of reduced recovery is broadly consistent with the tank test results reported by TMC, where pickup efficiencies of 86--99\% were attained for Type~1 nodules. In comparison, efficiencies dropped to 71\% for Type~2/3 nodules in their native placement and 44\% for nodules displaced into the sediment bed \citep[Tables~12.8--12.9]{AMC2025NORIPFS}, although these physical placement conditions are not directly equivalent to the terrain configurations adopted in our simulations.

The exposure analysis indicates that reduced access to the intake envelope contributes to the lower recovery in S2 and S3. Because terrain, coverage, and nodule sizes vary together, the differences between scenarios cannot be attributed to a single factor. Their magnitude also depends on the adopted head-clearance strategy and jet-interaction model.

The tracked-collector case thus provides a reference for the scale of collection outputs and shows how the framework relates changes in recovery to nodule exposure and operating conditions. This assessment provides the basis for applying the framework to the proposed distributed configuration in the next section.

\section{Application to Distributed Collection and System Comparison}
\label{sec:exp:system}
\label{sec:distributed_parametric}

Following the tracked-collector assessment, the framework is applied to a proposed four-AUV collection configuration. A detector comparison first establishes the perception configuration used in the mission estimate. The task records are then used to estimate fleet output and identify the operations that limit performance. Finally, normal operation and temporary single-unit pauses are compared with the tracked-collector case.

\subsection{Detector Comparison in an Eight-Arm Collection Benchmark}
\label{subsec:detector_collection_benchmark}

An eight-arm collection benchmark is used to assess how different
visual detectors affect downstream collection performance.
Mask R-CNN, RT-DETR, YOLO, and RetinaNet are evaluated using the
same depth back-projection and Delta-manipulator inverse-kinematics
pipeline.

Each detector is evaluated over 20 collection cycles per arm,
giving 160 individual arm attempts without retries.
Grasp success is evaluated after the settling phase using
the criterion defined in
Section~\ref{subsubsec:manipulator_motion}.
All attempts enter the percentage denominator, including
those with no usable target localization or no feasible
inverse-kinematics (IK) solution.
An executed grasp that does not satisfy the success criterion
is recorded as a grasp failure.
Table~\ref{tab:detector_collection_benchmark} summarizes the
collection outcomes and failure-mode distributions.

\begin{table}[!htbp]
    \centering
    \caption{Collection outcomes in the eight-arm benchmark.
    Entries report percentages, with counts in parentheses.}
    \label{tab:detector_collection_benchmark}
    \begin{tabular}{lrrrr}
        \hline
        Detector & Success & No detection & IK failure & Grasp failure \\
        \hline
        Mask R-CNN & 70.6\% (113) & 17.5\% (28)
                    & 5.0\% (8) & 6.9\% (11) \\
        RT-DETR    & 65.6\% (105) & 13.8\% (22)
                    & 13.1\% (21) & 7.5\% (12) \\
        YOLO       & 61.3\% (98) & 20.6\% (33)
                    & 9.4\% (15) & 8.8\% (14) \\
        RetinaNet  & 58.1\% (93) & 16.3\% (26)
                    & 16.3\% (26) & 9.4\% (15) \\
        \hline
    \end{tabular}
\end{table}

Mask R-CNN achieves the highest collection success rate of 70.6\%,
followed by RT-DETR, YOLO, and RetinaNet.
Although RT-DETR has the lowest no-detection rate of 13.8\%,
its IK-failure rate is higher than that of Mask R-CNN
(13.1\% versus 5.0\%).
This result illustrates that detecting more targets does not
necessarily yield more successful collections: the localized
targets must also support feasible grasp execution.

The failure distributions reveal different limitations across
the evaluated pipelines. No detection is the largest failure
category for YOLO, whereas RetinaNet records the highest
rates of IK and grasp failure. Failed grasps account for 6.9--9.4\% of
the outcomes, while no detection and IK failure together account
for 22.5--32.5\%. These results identify detection availability
and target feasibility as important limitations in this benchmark,
alongside grasp retention.

Based on its highest collection success rate among the evaluated
detectors, Mask R-CNN is adopted for the subsequent distributed
collection performance estimation. 

\subsection{Scenario Settings and Mission Accounting}
\label{subsec:distributed_settings}

The four-AUV operating scenario is a flat $50 \times 50$~m seed-7
field containing 100{,}178 nodules.
Using the adopted wet-mass model, the initial inventory totals
42.510~t. The field is divided into four operating partitions,
with 23 collection lanes allocated as 6, 6, 6, and 5 at an
effective spacing of 2.174~m.

Each AUV carries eight Delta manipulators and uses Mask R-CNN
for target localization. Collection motion follows
Section~\ref{subsubsec:manipulator_motion}. In this four-AUV configuration,
target-to-arm assignment uses maximum matching based on
kinematic reachability, followed by parallel grasp
execution. Failed targets may be re-detected and assigned to another
reachable arm that has not previously attempted them. Successful
mass is counted once per nodule identifier. Return, docking, and payload transfer follow the task
sequence defined in Section~\ref{subsec:docking_delivery}.

\begin{table}[!htbp]
\centering
\caption{Principal settings for distributed collection estimation.}
\label{tab:dist_params}
\begingroup
\small
\setlength{\tabcolsep}{5pt}
\renewcommand{\arraystretch}{1.15}
\begin{tabularx}{\linewidth}{@{}Xr@{}}
\toprule
\textbf{Parameter} & \textbf{Setting} \\
\midrule
Operating area & $50\times50$~m \\
AUV fleet size & 4 \\
Manipulators per AUV & 8 \\
Collection travel speed & 0.4~m/s \\
Lane allocation & 6 / 6 / 6 / 5 \\
Detection confidence threshold & 0.50 \\
Perception latency per observation & 0.10~s \\
Grasp / release duration per batch & 1.7 / 0.3~s \\
Payload capacity per AUV & 4000~kg \\
Logical unloading duration & 10~s \\
\bottomrule
\end{tabularx}
\endgroup
\end{table}

Table~\ref{tab:dist_params} summarizes the four-AUV operating scenario over the
$50\times50$~m seed-7 field.
Each AUV operates within its assigned
partition along the prescribed collection lanes under the
robot-centric streaming framework, and the detector benchmark in
Section~\ref{subsec:detector_collection_benchmark} selects the visual
front-end.

Travel, perception, grasping, and release proceed sequentially
within each AUV. Perception incurs the prescribed delay per image,
and parallel grasping and release are timed once per batch.
Collection travel is calculated along the target route at the
specified speed. Approach, return, and docking durations are
obtained from independent stage simulations using the target-field
geometry and added to the collection estimate.

Each docking trial starts from the corresponding return-end horizontal
position and heading, with altitude set to 1~m and translational
velocity initialized to zero. The target position is $(0,0,1)$~m
with zero heading. The position, heading, and speed tolerances in
Eq.~\eqref{eq:distributed_docking_success} are 0.10~m,
$8^\circ$, and 0.05~m/s, respectively. Each trial terminates when
these conditions are met or the 60~s time limit is reached.
No prescribed current disturbance or target-position perturbation
is applied in these nominal docking trials.

Successful docking triggers the prescribed 10~s logical unloading
stage, with independent station access assumed. Fleet completion
time is the maximum individual mission duration through unloading.
Full-mission production rate is calculated as the total
estimated collected wet mass divided by fleet completion time.
Under the adopted logical-transfer model, no material loss is
assigned to return, docking, or unloading. Since all four nominal docking trials succeed and no transfer loss is assumed, estimated delivered mass equals estimated collected mass.

\subsection{Performance Estimates for the Four-AUV Configuration}
\label{subsec:distributed_performance}

\begin{table}[!htbp]
\centering
\caption{Estimated mass and task durations for the four-AUV configuration.}
\label{tab:distributed_outputs_final}
\begingroup
\small
\setlength{\tabcolsep}{5pt}
\renewcommand{\arraystretch}{1.15}
\begin{tabularx}{\linewidth}{@{}Xrrr@{}}
\toprule
\textbf{AUV} & \shortstack{\textbf{Mass}\\(t)}
& \shortstack{\textbf{Collection}\\(h)}
& \shortstack{\textbf{Full mission}\\(h)} \\
\midrule
1 & 2.640 & 4.385 & 4.428 \\
2 & 2.740 & 4.511 & 4.553 \\
3 & 2.700 & 4.398 & 4.446 \\
4 & 2.147 & 3.590 & 3.640 \\
\midrule
Fleet & 10.227 & 4.511 & 4.553 \\
\bottomrule
\end{tabularx}
\par\vspace{4pt}
\begin{minipage}{\linewidth}
\footnotesize Mass denotes the estimated collected and delivered
wet mass. Fleet mass is the sum of individual outputs; fleet times
are the corresponding maxima. Full-mission time combines the
collection estimates with approach, return, docking, and unloading.
\end{minipage}
\endgroup
\end{table}

Under the settings in
Table~\ref{tab:dist_params},
the four-AUV configuration collects an estimated 10.227~t,
corresponding to a field mass recovery of 24.06\%.
As summarized in Table~\ref{tab:distributed_outputs_final},
collection-only completion time is 4.511~h, increasing to
4.553~h when approach, return, docking, and unloading are
included. The collection-stage and full-mission production rates are
2.267 and 2.246~wet t/h, respectively. Individual AUV payloads range from
2.147 to 2.740~t, within the configured capacity.

Table~\ref{tab:distributed_docking_results} reports the four
independent docking outcomes under the nominal conditions
specified in Section~\ref{subsec:distributed_settings}.
All four trials met the terminal conditions in
Eq.~\eqref{eq:distributed_docking_success}.
Docking durations ranged from 6.24 to 6.72~s.
Terminal position errors were approximately 0.042--0.043~m,
heading errors were below $0.07^\circ$, and translational
speeds were below 0.05~m/s. No contact with the docking guide
rails was recorded.

\begin{table}[!htbp]
	\centering
	\caption{Docking outcomes for the four AUVs under nominal conditions.}
	\label{tab:distributed_docking_results}
	\begingroup
	\small
	\setlength{\tabcolsep}{3pt}
	\renewcommand{\arraystretch}{1.15}
	\begin{tabularx}{\linewidth}{@{}Xrrrr@{}}
		\toprule
		\textbf{AUV}
		& \shortstack{\textbf{Time}\\(s)}
		& \shortstack{$e_p$\\(m)}
		& \shortstack{$e_\psi$\\($^\circ$)}
		& \shortstack{\textbf{Speed}\\(m/s)} \\
		\midrule
		1 & 6.24 & 0.0427 & 0.035 & 0.0456 \\
		2 & 6.38 & 0.0424 & 0.053 & 0.0478 \\
		3 & 6.34 & 0.0427 & 0.048 & 0.0458 \\
		4 & 6.72 & 0.0423 & 0.067 & 0.0489 \\
		\bottomrule
	\end{tabularx}
	\par\vspace{4pt}
	\begin{minipage}{\linewidth}
		\footnotesize
		All four trials satisfied the simultaneous terminal thresholds:
		position error $\leq 0.10$~m, heading error $\leq 8^\circ$,
		and translational speed $\leq 0.05$~m/s.
		No prescribed current disturbance was applied.
	\end{minipage}
	\endgroup
\end{table}

For AUV~2, which determines fleet completion time, docking
and unloading require 6.38 and 10~s, respectively.
Together, these stages account for approximately 0.10\%
of its reported 4.553~h full-mission duration.

Grasping and release accounted for 64.4\% of the collection
duration of AUV~2, which determined fleet completion time.
Across nonempty grasp batches, an average of 1.978 of the eight
installed arms was active per batch, with a maximum of seven. These records identify
grasp-and-release operations as the dominant collection-time
component, accompanied by low average batch-level concurrency.

\subsection{System Comparison under Normal Operation}
\label{sec:system_normal}

The tracked-collector simulation and four-AUV mission estimate in
Section~\ref{subsec:distributed_performance} are compared for the
same flat $50\times50\,\mathrm{m}$ target field and initial inventory.
Each result accounts for the configuration's collection route and
associated transport or delivery stages.
The comparison reports collected mass, field mass
recovery, full-mission completion time, and average
production rate.

Completion time includes
scanning, turning, lane transitions, buffer waits, and final
buffer drainage for the tracked-collector system,
and perception, manipulation, collection-route travel,
approach, return, docking, and unloading for
the distributed system. The distributed fleet time
is the maximum individual AUV mission duration.
Production rate is evaluated over this complete time
window.

\begin{table}[!htbp]
\centering
\caption{Tracked-collector simulation and four-AUV mission estimate
under normal operation for the flat seed-7 field.}
\label{tab:system_normal}

\begingroup
\small
\setlength{\tabcolsep}{5pt}
\renewcommand{\arraystretch}{1.15}

\begin{tabularx}{\linewidth}{
    @{}
    >{\raggedright\arraybackslash}X
    >{\centering\arraybackslash}p{0.22\linewidth}
    >{\centering\arraybackslash}p{0.25\linewidth}
    @{}
}
\toprule
\textbf{Metric}
& \textbf{Tracked collector}
& \textbf{Four-AUV} \\
\midrule

Collected assumed wet mass (t)
& 33.516
& 10.227 \\

Field mass recovery (\%)
& 78.84
& 24.06 \\

Full-mission completion time (h)
& 0.529
& 4.553 \\

Full-mission production rate (wet t/h)
& 63.34
& 2.25 \\

\bottomrule
\end{tabularx}

\par\smallskip
\begin{minipage}{\linewidth}
\footnotesize
Mass values follow the adopted wet-mass model.
Production rates use collected wet mass and unrounded
mission durations. Accounting endpoints are the local
outlet for the tracked collector and logical unloading
at the transfer station for distributed collection;
downstream transport to a common reception point is
outside the reported mission scope.
\end{minipage}

\endgroup
\end{table}

Table~\ref{tab:system_normal} summarizes the resulting
mission outputs. The tracked-collector configuration collects
33.516~t with a field mass recovery of 78.84\% and a
production rate of 63.34~wet t/h. The four-AUV
configuration collects 10.227~t with a recovery of
24.06\% and a production rate of approximately
2.25~wet t/h.

The task records relate these outputs to the collection
workflows. The tracked collector proceeds continuously
along scanning lanes, whereas AUV collection comprises
repeated perception, target assignment, and parallel
grasp-and-release batches. Grasping and release account
for 64.4\% of the collection duration of AUV~2, which
determines fleet completion time. An average of
1.978 arms is active per batch during collection, linking the
mission duration to realized manipulator concurrency.

The normal-operation comparison therefore favors the tracked collector in both field recovery and production rate for the configurations studied. The next comparison examines how a temporary pause changes collection progress relative to each configuration's own baseline.

\subsection{System Comparison under Temporary Equipment Outages}
\label{sec:system_outage}

Temporary equipment outages are evaluated by replaying collection
event timelines. For the distributed case, the replay uses the same
collection event timelines and baseline durations as the
normal-operation analysis. For each configuration, $T_0$ denotes its own normal full-mission
duration. The tracked collector or one AUV is paused
at $0.2T_0$ for a duration of $0.2T_0$ and then resumes
its original task. Previously collected mass and task
progress are retained, and no additional restart time
is imposed. In the distributed configuration, the other
AUVs continue operating without task reassignment.
The same fractional outage duration is applied to both
configurations; the absolute downtime therefore differs
between them.

The response is quantified by collected-mass retention
at the baseline deadline and the relative increase in
mission completion time:
\begin{equation}
\begin{aligned}
R_M
&=
\frac{M_{\mathrm{fault}}(T_0)}
     {M_{\mathrm{healthy}}(T_0)}
\times100\%, \\
\Delta_T
&=
\left(
\frac{T_{\mathrm{fault}}}{T_0}-1
\right)\times100\%.
\end{aligned}
\label{eq:system_outage_metrics}
\end{equation}

Here, $T_{\mathrm{fault}}$ is the completion time under
interruption, while $M_{\mathrm{healthy}}(T_0)$ and
$M_{\mathrm{fault}}(T_0)$ are the cumulative collected
masses at the corresponding baseline deadline under
normal and interrupted operation, respectively.
Thus, $R_M$ measures retained collection progress,
and $\Delta_T$ measures the completion-time penalty.
Collected mass includes material onboard or in the
buffer together with material already discharged
or unloaded.

\begin{table}[!htbp]
\centering
\caption{Simulated system response to temporary single-unit outages.}
\label{tab:system_outage}

\begingroup
\small
\setlength{\tabcolsep}{4pt}
\renewcommand{\arraystretch}{1.15}

\begin{tabularx}{\linewidth}{@{}lXrrr@{}}
\toprule
\textbf{System}
& \textbf{Outage target}
& \shortstack{Mass retention\\(\%)}
& \shortstack{Completion\\time (h)}
& \shortstack{Time increase\\(\%)} \\
\midrule

Tracked collector
& Collector
& 80.126 & 0.635 & 20.000 \\

\addlinespace

Distributed
& AUV~1
& 97.944 & 5.339 & 17.267 \\

& AUV~2
& 96.416 & 5.463 & 20.000 \\

& AUV~3
& 96.601 & 5.356 & 17.653 \\

& AUV~4
& 100.000 & 4.553 & 0.000 \\

& Mean of four cases
& 97.740 & 5.178 & 13.730 \\

\bottomrule
\end{tabularx}

\par\smallskip
\begin{minipage}{\linewidth}
\footnotesize
Each case uses its own system's normal completion time,
approximately 0.529~h for the tracked collector and
4.553~h for distributed collection.
\end{minipage}

\endgroup
\end{table}

Table~\ref{tab:system_outage} summarizes the interruption
responses. For the tracked collector, the interruption
shifts the collection timeline, giving 26.855~t at the
baseline deadline compared with 33.516~t under normal
operation. The corresponding mass retention is
80.126\%, and mission completion time increases by
20\%. Resuming the original task recovers the baseline
final collected mass.

Across the four distributed interruption cases,
mean mass retention is 97.740\%, with a mean
completion-time increase of 13.730\%. The response
varies with the interrupted AUV's position in the fleet
schedule. Interrupting AUV~2, which determines baseline
fleet completion time, extends mission duration by
20\%. In contrast, AUV~4 accommodates the interruption
within its schedule slack, leaving fleet completion
time and collected mass at the baseline deadline
unchanged.

The smaller relative loss in the distributed cases follows from continued collection by the unaffected AUVs and the available slack in their schedules. Under these prescribed pauses, the fleet retains a larger fraction of its normal collected mass and incurs a smaller average completion-time penalty. This result identifies an advantage in continuity for the modeled distributed configuration, whose normal recovery and production rate remain lower than those of the tracked collector.

\section{Conclusions}
\label{sec:conclusion}

This study developed a MuJoCo-based framework for deep-sea nodule collection using digital asset decoupling and robot-centric streaming. Digital asset decoupling assigns CAD modeling to contact-critical robot components and AI-assisted generation to environmental objects according to their task requirements. Robot-centric streaming combines a bounded local scene with persistent global nodule records. Under the idealized moving-collection rule, it reproduced full-scene capture histories while reducing peak process memory across the tested field sizes.

The conventional tracked-collector case produced outputs comparable in magnitude to published engineering references, supporting the plausibility of the collection model. Its environmental analyses linked recovery changes to nodule exposure, with collection-head clearance providing a possible explanation. The subsequent four-AUV mission estimate identified limited manipulator concurrency and time spent on grasping and release as constraints on mission performance. Compared with the tracked collector, the proposed fleet had lower normal field recovery and production rate, but retained a larger fraction of its normal collected mass under the prescribed single-unit pauses. These results illustrate how the framework can relate collection performance and operational continuity to the task processes within each configuration.

Further verification will examine contact and object displacement across streaming boundaries. Physical validation of the collection models and more detailed material-transfer processes are needed to assess field performance. Coordinated task recovery after interruptions will also be investigated to determine how fleet scheduling affects the continuity observed here.

\vspace{6pt} 

\section*{Funding}

\begin{sloppypar}
This work was supported by the Natural Science Foundation of Shandong Province (ZR2024QE311), National Natural Science Foundation of China (52405044), Fundamental Research Funds for Central Universities (202413017).
\end{sloppypar}

\section*{Declaration of competing interest}

The authors declare that they have no known competing financial interests or personal relationships that could have appeared to influence the work reported in this paper.

\section*{Data availability}

 The data that support the findings of this study are available from the corresponding author upon reasonable request.

%% file: main.bbl
\begin{thebibliography}{36}
\expandafter\ifx\csname natexlab\endcsname\relax\def\natexlab#1{#1}\fi
\providecommand{\url}[1]{\texttt{#1}}
\providecommand{\href}[2]{#2}
\providecommand{\path}[1]{#1}
\providecommand{\DOIprefix}{doi:}
\providecommand{\ArXivprefix}{arXiv:}
\providecommand{\URLprefix}{URL: }
\providecommand{\Pubmedprefix}{pmid:}
\providecommand{\doi}[1]{\href{http://dx.doi.org/#1}{\path{#1}}}
\providecommand{\Pubmed}[1]{\href{pmid:#1}{\path{#1}}}
\providecommand{\bibinfo}[2]{#2}
\ifx\xfnm\relax \def\xfnm[#1]{\unskip,\space#1}\fi
\bibitem[{Akkaynak and Treibitz(2018)}]{akkaynak2018}
\bibinfo{author}{Akkaynak, D.}, \bibinfo{author}{Treibitz, T.},
  \bibinfo{year}{2018}.
\newblock \bibinfo{title}{A revised underwater image formation model}, in:
  \bibinfo{booktitle}{2018 IEEE/CVF Conference on Computer Vision and Pattern
  Recognition}, pp. \bibinfo{pages}{6723--6732}.
\newblock \DOIprefix\doi{10.1109/cvpr.2018.00703}.
\bibitem[{Akkaynak and Treibitz(2019)}]{seathru2019}
\bibinfo{author}{Akkaynak, D.}, \bibinfo{author}{Treibitz, T.},
  \bibinfo{year}{2019}.
\newblock \bibinfo{title}{{Sea-Thru}: A method for removing water from
  underwater images}, in: \bibinfo{booktitle}{2019 IEEE/CVF Conference on
  Computer Vision and Pattern Recognition (CVPR)}, pp.
  \bibinfo{pages}{1682--1691}.
\newblock \DOIprefix\doi{10.1109/cvpr.2019.00178}.
\bibitem[{Alhaddad et~al.(2023)Alhaddad, Mehta and Helmons}]{alhaddad2023}
\bibinfo{author}{Alhaddad, S.}, \bibinfo{author}{Mehta, D.},
  \bibinfo{author}{Helmons, R.}, \bibinfo{year}{2023}.
\newblock \bibinfo{title}{Mining of deep-seabed nodules using a
  {Coand\u{a}}-effect-based collector}.
\newblock \bibinfo{journal}{Results Eng.} \bibinfo{volume}{17},
  \bibinfo{pages}{100852}.
\newblock \DOIprefix\doi{10.1016/j.rineng.2022.100852}.
\bibitem[{{AMC Consultants}(2025)}]{AMC2025NORIPFS}
\bibinfo{author}{{AMC Consultants}}, \bibinfo{year}{2025}.
\newblock \bibinfo{title}{Technical Report Summary of Prefeasibility Study of
  {NORI} Area {D}, {Clarion Clipperton Zone}}.
\newblock \bibinfo{type}{Technical report} \bibinfo{number}{0225054}. AMC
  Consultants.
\newblock \URLprefix
  \url{https://metals.co/wp-content/uploads/2025/08/0225054-TRS-PFS-for-NORI-Area-D_31-July-2025_FOR-FILING.pdf}.
  \bibinfo{note}{30 July 2025. Accessed 11 October 2026}.
\bibitem[{Amer et~al.(2023)Amer, {\'A}lvarez-Tu{\~n}{\'o}n, U{\u g}urlu,
  Le~Fevre~Sejersen, Brodskiy and Kayacan}]{amer2023}
\bibinfo{author}{Amer, A.}, \bibinfo{author}{{\'A}lvarez-Tu{\~n}{\'o}n, O.},
  \bibinfo{author}{U{\u g}urlu, H.{\.I}.}, \bibinfo{author}{Le~Fevre~Sejersen,
  J.}, \bibinfo{author}{Brodskiy, Y.}, \bibinfo{author}{Kayacan, E.},
  \bibinfo{year}{2023}.
\newblock \bibinfo{title}{{UNav-Sim}: A visually realistic underwater robotics
  simulator and synthetic data-generation framework}, in:
  \bibinfo{booktitle}{2023 21st International Conference on Advanced Robotics
  (ICAR)}, pp. \bibinfo{pages}{570--576}.
\newblock \DOIprefix\doi{10.1109/ICAR58858.2023.10406819}.
\bibitem[{Chen et~al.(2024)Chen, Yang, Zhao, Tao, Mao and
  Li}]{Chen2024MiningControl}
\bibinfo{author}{Chen, Q.}, \bibinfo{author}{Yang, J.}, \bibinfo{author}{Zhao,
  W.}, \bibinfo{author}{Tao, L.}, \bibinfo{author}{Mao, J.},
  \bibinfo{author}{Li, Z.}, \bibinfo{year}{2024}.
\newblock \bibinfo{title}{Algorithms for dynamic control of a deep-sea mining
  vehicle based on deep reinforcement learning}.
\newblock \bibinfo{journal}{Ocean Eng.} \bibinfo{volume}{298},
  \bibinfo{pages}{117199}.
\newblock \DOIprefix\doi{10.1016/j.oceaneng.2024.117199}.
\bibitem[{Chu et~al.(2025)Chu, Huang, Li, Lin, Li, Carlucho, Petillot and
  Yang}]{Chu2025MarineGym}
\bibinfo{author}{Chu, S.}, \bibinfo{author}{Huang, Z.}, \bibinfo{author}{Li,
  Y.}, \bibinfo{author}{Lin, M.}, \bibinfo{author}{Li, D.},
  \bibinfo{author}{Carlucho, I.}, \bibinfo{author}{Petillot, Y.R.},
  \bibinfo{author}{Yang, C.}, \bibinfo{year}{2025}.
\newblock \bibinfo{title}{{MarineGym}: A high-performance reinforcement
  learning platform for underwater robotics}, in: \bibinfo{booktitle}{2025
  IEEE/RSJ International Conference on Intelligent Robots and Systems (IROS)},
  pp. \bibinfo{pages}{17146--17153}.
\newblock \DOIprefix\doi{10.1109/IROS60139.2025.11246146}.
\bibitem[{Cie{\'s}lak(2019)}]{cieslak2019}
\bibinfo{author}{Cie{\'s}lak, P.}, \bibinfo{year}{2019}.
\newblock \bibinfo{title}{{Stonefish}: An advanced open-source simulation tool
  designed for marine robotics, with a {ROS} interface}, in:
  \bibinfo{booktitle}{OCEANS 2019 - Marseille}, pp. \bibinfo{pages}{1--6}.
\newblock \DOIprefix\doi{10.1109/OCEANSE.2019.8867434}.
\bibitem[{Cui et~al.(2024)Cui, Ma, Zhang, Liu and
  Xie}]{Cui2024NoduleGrabbingPath}
\bibinfo{author}{Cui, C.}, \bibinfo{author}{Ma, P.}, \bibinfo{author}{Zhang,
  Q.}, \bibinfo{author}{Liu, G.}, \bibinfo{author}{Xie, Y.},
  \bibinfo{year}{2024}.
\newblock \bibinfo{title}{Grabbing path extraction of deep-sea manganese
  nodules based on improved {YOLOv5}}.
\newblock \bibinfo{journal}{J. Mar. Sci. Eng.} \bibinfo{volume}{12},
  \bibinfo{pages}{1433}.
\newblock \DOIprefix\doi{10.3390/jmse12081433}.
\bibitem[{Haider and Levenspiel(1989)}]{haider1989drag}
\bibinfo{author}{Haider, A.}, \bibinfo{author}{Levenspiel, O.},
  \bibinfo{year}{1989}.
\newblock \bibinfo{title}{Drag coefficient and terminal velocity of spherical
  and nonspherical particles}.
\newblock \bibinfo{journal}{Powder Technol.} \bibinfo{volume}{58},
  \bibinfo{pages}{63--70}.
\newblock \DOIprefix\doi{10.1016/0032-5910(89)80008-7}.
\bibitem[{Hein et~al.(2013)Hein, Mizell, Koschinsky and Conrad}]{hein2013}
\bibinfo{author}{Hein, J.R.}, \bibinfo{author}{Mizell, K.},
  \bibinfo{author}{Koschinsky, A.}, \bibinfo{author}{Conrad, T.A.},
  \bibinfo{year}{2013}.
\newblock \bibinfo{title}{Deep-ocean mineral deposits as a source of critical
  metals for high- and green-technology applications: Comparison with
  land-based resources}.
\newblock \bibinfo{journal}{Ore Geol. Rev.} \bibinfo{volume}{51},
  \bibinfo{pages}{1--14}.
\newblock \DOIprefix\doi{10.1016/j.oregeorev.2012.12.001}.
\bibitem[{H\"{o}lzer and Sommerfeld(2008)}]{holzer2008drag}
\bibinfo{author}{H\"{o}lzer, A.}, \bibinfo{author}{Sommerfeld, M.},
  \bibinfo{year}{2008}.
\newblock \bibinfo{title}{New simple correlation formula for the drag
  coefficient of non-spherical particles}.
\newblock \bibinfo{journal}{Powder Technol.} \bibinfo{volume}{184},
  \bibinfo{pages}{361--365}.
\newblock \DOIprefix\doi{10.1016/j.powtec.2007.08.021}.
\bibitem[{Hussein et~al.(1994)Hussein, Capp and George}]{hussein1994jet}
\bibinfo{author}{Hussein, H.J.}, \bibinfo{author}{Capp, S.P.},
  \bibinfo{author}{George, W.K.}, \bibinfo{year}{1994}.
\newblock \bibinfo{title}{Velocity measurements in a high-{Reynolds}-number,
  momentum-conserving, axisymmetric, turbulent jet}.
\newblock \bibinfo{journal}{J. Fluid Mech.} \bibinfo{volume}{258},
  \bibinfo{pages}{31--75}.
\newblock \DOIprefix\doi{10.1017/s002211209400323x}.
\bibitem[{Jia et~al.(2024)Jia, Yang and Su}]{jia2024coarse}
\bibinfo{author}{Jia, H.}, \bibinfo{author}{Yang, J.}, \bibinfo{author}{Su,
  X.}, \bibinfo{year}{2024}.
\newblock \bibinfo{title}{Numerical study on coarse granular flow and
  performance characteristics of the {Coand\u{a}} effect-based collector for
  deep sea mining}.
\newblock \bibinfo{journal}{Appl. Ocean Res.} \bibinfo{volume}{148},
  \bibinfo{pages}{104033}.
\newblock \DOIprefix\doi{10.1016/j.apor.2024.104033}.
\bibitem[{Jun and Nichol(2023)}]{Jun2023}
\bibinfo{author}{Jun, H.}, \bibinfo{author}{Nichol, A.}, \bibinfo{year}{2023}.
\newblock \bibinfo{title}{{Shap-E}: Generating conditional 3d implicit
  functions}.
\newblock \bibinfo{howpublished}{arXiv preprint arXiv:2305.02463}.
\bibitem[{Li et~al.(2018)Li, Skinner, Eustice and
  Johnson-Roberson}]{watergan2018}
\bibinfo{author}{Li, J.}, \bibinfo{author}{Skinner, K.A.},
  \bibinfo{author}{Eustice, R.M.}, \bibinfo{author}{Johnson-Roberson, M.},
  \bibinfo{year}{2018}.
\newblock \bibinfo{title}{{WaterGAN}: Unsupervised generative network to enable
  real-time color correction of monocular underwater images}.
\newblock \bibinfo{journal}{IEEE Robot. Autom. Lett.} \bibinfo{volume}{3},
  \bibinfo{pages}{387--394}.
\newblock \DOIprefix\doi{10.1109/lra.2017.2730363}.
\bibitem[{Li et~al.(2024)Li, Han and Li}]{li2024}
\bibinfo{author}{Li, Y.}, \bibinfo{author}{Han, Z.}, \bibinfo{author}{Li, Z.},
  \bibinfo{year}{2024}.
\newblock \bibinfo{title}{Numerical simulation and experimental study of a
  deep-sea polymetallic nodule collector based on the {Coanda} effect}.
\newblock \bibinfo{journal}{Minerals} \bibinfo{volume}{14},
  \bibinfo{pages}{915}.
\newblock \DOIprefix\doi{10.3390/min14090915}.
\bibitem[{Manh{\~a}es et~al.(2016)Manh{\~a}es, Scherer, Voss, Douat and
  Rauschenbach}]{manhaes2016}
\bibinfo{author}{Manh{\~a}es, M.M.M.}, \bibinfo{author}{Scherer, S.A.},
  \bibinfo{author}{Voss, M.}, \bibinfo{author}{Douat, L.R.},
  \bibinfo{author}{Rauschenbach, T.}, \bibinfo{year}{2016}.
\newblock \bibinfo{title}{{UUV Simulator}: A gazebo-based package for
  underwater intervention and multi-robot simulation}, in:
  \bibinfo{booktitle}{OCEANS 2016 MTS/IEEE Monterey}, pp.
  \bibinfo{pages}{1--8}.
\newblock \DOIprefix\doi{10.1109/OCEANS.2016.7761080}.
\bibitem[{Miller et~al.(2018)Miller, Thompson, Johnston and
  Santillo}]{miller2018}
\bibinfo{author}{Miller, K.A.}, \bibinfo{author}{Thompson, K.F.},
  \bibinfo{author}{Johnston, P.}, \bibinfo{author}{Santillo, D.},
  \bibinfo{year}{2018}.
\newblock \bibinfo{title}{An overview of seabed mining including the current
  state of development, environmental impacts, and knowledge gaps}.
\newblock \bibinfo{journal}{Front. Mar. Sci.} \bibinfo{volume}{4},
  \bibinfo{pages}{418}.
\newblock \DOIprefix\doi{10.3389/fmars.2017.00418}.
\bibitem[{{Nauru Ocean Resources Inc.}(2022)}]{NORI2022CollectorEIS}
\bibinfo{author}{{Nauru Ocean Resources Inc.}}, \bibinfo{year}{2022}.
\newblock \bibinfo{title}{{NORI-D} Collector Test Environmental Impact
  Statement, Chapters 1--5}.
\newblock \bibinfo{type}{Environmental impact statement}. Nauru Ocean Resources
  Inc.
\newblock \URLprefix
  \url{https://metals.co/wp-content/uploads/dlm_uploads/2022/12/NORI-D-Collector-Test-EIS-Final-Chapter-1-5.pdf}.
  \bibinfo{note}{final, revision V20, 1 March 2022. Accessed 11 October 2026}.
\bibitem[{Neuendorf and Wygnanski(1999)}]{neuendorf1999walljet}
\bibinfo{author}{Neuendorf, R.}, \bibinfo{author}{Wygnanski, I.},
  \bibinfo{year}{1999}.
\newblock \bibinfo{title}{On a turbulent wall jet flowing over a circular
  cylinder}.
\newblock \bibinfo{journal}{J. Fluid Mech.} \bibinfo{volume}{381},
  \bibinfo{pages}{1--25}.
\newblock \DOIprefix\doi{10.1017/s0022112098003668}.
\bibitem[{Potokar et~al.(2022)Potokar, Ashford, Kaess and
  Mangelson}]{Potokar2022}
\bibinfo{author}{Potokar, E.}, \bibinfo{author}{Ashford, S.},
  \bibinfo{author}{Kaess, M.}, \bibinfo{author}{Mangelson, J.G.},
  \bibinfo{year}{2022}.
\newblock \bibinfo{title}{{HoloOcean}: An underwater robotics simulator}, in:
  \bibinfo{booktitle}{2022 IEEE International Conference on Robotics and
  Automation (ICRA)}, pp. \bibinfo{pages}{3040--3046}.
\newblock \URLprefix
  \url{https://robots.et.byu.edu/jmangelson/pubs/2022/Potokar22icra.pdf}.
\bibitem[{Prats et~al.(2012)Prats, Perez, Fernandez and Sanz}]{prats2012}
\bibinfo{author}{Prats, M.}, \bibinfo{author}{Perez, J.},
  \bibinfo{author}{Fernandez, J.J.}, \bibinfo{author}{Sanz, P.J.},
  \bibinfo{year}{2012}.
\newblock \bibinfo{title}{An open source tool for simulation and supervision of
  underwater intervention missions}, in: \bibinfo{booktitle}{2012 IEEE/RSJ
  International Conference on Intelligent Robots and Systems}, pp.
  \bibinfo{pages}{2577--2582}.
\newblock \DOIprefix\doi{10.1109/iros.2012.6385788}.
\bibitem[{Song et~al.(2025)Song, Ma, Bagoren, Sethuraman, Zhang and
  Skinner}]{song2025}
\bibinfo{author}{Song, J.}, \bibinfo{author}{Ma, H.}, \bibinfo{author}{Bagoren,
  O.}, \bibinfo{author}{Sethuraman, A.}, \bibinfo{author}{Zhang, Y.},
  \bibinfo{author}{Skinner, K.A.}, \bibinfo{year}{2025}.
\newblock \bibinfo{title}{{OceanSim}: A {GPU}-accelerated underwater robot
  perception simulation framework}, in: \bibinfo{booktitle}{2025 IEEE/RSJ
  International Conference on Intelligent Robots and Systems (IROS)}, pp.
  \bibinfo{pages}{1526--1533}.
\newblock \DOIprefix\doi{10.1109/IROS60139.2025.11246878}.
\bibitem[{Su et~al.(2024)Su, Wang, Chen, Ren, Zhu, Zhang and
  Lin}]{su2024critical}
\bibinfo{author}{Su, X.}, \bibinfo{author}{Wang, H.}, \bibinfo{author}{Chen,
  B.}, \bibinfo{author}{Ren, Y.}, \bibinfo{author}{Zhu, Z.},
  \bibinfo{author}{Zhang, Y.}, \bibinfo{author}{Lin, R.}, \bibinfo{year}{2024}.
\newblock \bibinfo{title}{Migration characteristics of nodules at the critical
  position of a {Coand\u{a}} effect harvesting model}.
\newblock \bibinfo{journal}{Ocean Eng.} \bibinfo{volume}{295},
  \bibinfo{pages}{116861}.
\newblock \DOIprefix\doi{10.1016/j.oceaneng.2024.116861}.
\bibitem[{Thorne(2005)}]{thorne2005}
\bibinfo{author}{Thorne, C.}, \bibinfo{year}{2005}.
\newblock \bibinfo{title}{Using a floating origin to improve fidelity and
  performance of large, distributed virtual worlds}, in:
  \bibinfo{booktitle}{2005 International Conference on Cyberworlds}, pp.
  \bibinfo{pages}{263--270}.
\newblock \DOIprefix\doi{10.1109/CW.2005.94}.
\bibitem[{{TMC the metals company Inc.}(2023)}]{TMC2022AnnualReport}
\bibinfo{author}{{TMC the metals company Inc.}}, \bibinfo{year}{2023}.
\newblock \bibinfo{title}{Annual Report 2022}.
\newblock \bibinfo{type}{Annual report}. TMC the metals company Inc.
\newblock \URLprefix
  \url{https://www.sec.gov/Archives/edgar/data/1798562/000110465923047877/tm2312599d4_ars.pdf}.
  \bibinfo{note}{reporting year 2022. See Company Highlights, p. 3. Accessed 11
  October 2026}.
\bibitem[{{TMC the metals company Inc.}(2026)}]{TMC2025AnnualReport}
\bibinfo{author}{{TMC the metals company Inc.}}, \bibinfo{year}{2026}.
\newblock \bibinfo{title}{Annual Report 2025: {Form 10-K} for the Fiscal Year
  Ended December 31, 2025}.
\newblock \bibinfo{type}{Annual report}. TMC the metals company Inc.
\newblock \URLprefix
  \url{https://investors.metals.co/static-files/6f151ae0-74b9-4d55-a254-43c3f892d62b}.
  \bibinfo{note}{filed 31 March 2026. See Item 2, Properties, p. 88. Accessed
  11 October 2026}.
\bibitem[{Todorov et~al.(2012)Todorov, Erez and Tassa}]{todorov2012}
\bibinfo{author}{Todorov, E.}, \bibinfo{author}{Erez, T.},
  \bibinfo{author}{Tassa, Y.}, \bibinfo{year}{2012}.
\newblock \bibinfo{title}{{MuJoCo}: A physics engine for model-based control},
  in: \bibinfo{booktitle}{2012 IEEE/RSJ International Conference on Intelligent
  Robots and Systems}, pp. \bibinfo{pages}{5026--5033}.
\newblock \DOIprefix\doi{10.1109/iros.2012.6386109}.
\bibitem[{Xing et~al.(2024)Xing, Wang and Liu}]{Xing2024WideAreaCoverage}
\bibinfo{author}{Xing, B.}, \bibinfo{author}{Wang, X.}, \bibinfo{author}{Liu,
  Z.}, \bibinfo{year}{2024}.
\newblock \bibinfo{title}{The wide-area coverage path planning strategy for
  deep-sea mining vehicle cluster based on deep reinforcement learning}.
\newblock \bibinfo{journal}{J. Mar. Sci. Eng.} \bibinfo{volume}{12},
  \bibinfo{pages}{316}.
\newblock \DOIprefix\doi{10.3390/jmse12020316}.
\bibitem[{Yang et~al.(2026)Yang, Wei, Xia and Liu}]{yang2026optimization}
\bibinfo{author}{Yang, Q.}, \bibinfo{author}{Wei, D.}, \bibinfo{author}{Xia,
  J.}, \bibinfo{author}{Liu, G.}, \bibinfo{year}{2026}.
\newblock \bibinfo{title}{Experimental study and parameter optimization of
  {Coand\u{a}}-effect-based collector of deep-sea polymetallic nodule}.
\newblock \bibinfo{journal}{Mar. Georesour. Geotechnol.} \bibinfo{volume}{44},
  \bibinfo{pages}{12--26}.
\newblock \DOIprefix\doi{10.1080/1064119x.2025.2477137}. \bibinfo{note}{first
  published online in 2025; assigned to volume 44, issue 1 (2026)}.
\bibitem[{Yang et~al.(2024)Yang, Wu, Kuang, Zhang, Li, Li, Sun, Wang and
  Liu}]{yang2024efficiency}
\bibinfo{author}{Yang, Y.}, \bibinfo{author}{Wu, H.}, \bibinfo{author}{Kuang,
  W.}, \bibinfo{author}{Zhang, Z.}, \bibinfo{author}{Li, L.},
  \bibinfo{author}{Li, C.}, \bibinfo{author}{Sun, L.}, \bibinfo{author}{Wang,
  C.}, \bibinfo{author}{Liu, Z.}, \bibinfo{year}{2024}.
\newblock \bibinfo{title}{Experimental investigation on collection efficiency
  of deep-sea hydraulic collection parameters}.
\newblock \bibinfo{journal}{Ocean Eng.} \bibinfo{volume}{312},
  \bibinfo{pages}{119245}.
\newblock \DOIprefix\doi{10.1016/j.oceaneng.2024.119245}.
\bibitem[{Yazdani et~al.(2020)Yazdani, Sammut, Yakimenko and
  Lammas}]{yazdani2020}
\bibinfo{author}{Yazdani, A.}, \bibinfo{author}{Sammut, K.},
  \bibinfo{author}{Yakimenko, O.}, \bibinfo{author}{Lammas, A.},
  \bibinfo{year}{2020}.
\newblock \bibinfo{title}{A survey of underwater docking guidance systems}.
\newblock \bibinfo{journal}{Robot. Auton. Syst.} \bibinfo{volume}{124},
  \bibinfo{pages}{103382}.
\newblock \DOIprefix\doi{10.1016/j.robot.2019.103382}.
\bibitem[{Zhang et~al.(2022)Zhang, Choi, Herman, Davis, Vogt, McCarrin, Vijay,
  Dutia, Lew, Peters and Bingham}]{Zhang2022DAVE}
\bibinfo{author}{Zhang, M.M.}, \bibinfo{author}{Choi, W.S.},
  \bibinfo{author}{Herman, J.}, \bibinfo{author}{Davis, D.},
  \bibinfo{author}{Vogt, C.}, \bibinfo{author}{McCarrin, M.},
  \bibinfo{author}{Vijay, Y.}, \bibinfo{author}{Dutia, D.},
  \bibinfo{author}{Lew, W.}, \bibinfo{author}{Peters, S.},
  \bibinfo{author}{Bingham, B.}, \bibinfo{year}{2022}.
\newblock \bibinfo{title}{{DAVE} aquatic virtual environment: Toward a general
  underwater robotics simulator}, in: \bibinfo{booktitle}{2022 IEEE/OES
  Autonomous Underwater Vehicles Symposium (AUV)}, pp. \bibinfo{pages}{1--8}.
\newblock \DOIprefix\doi{10.1109/AUV53081.2022.9965808}.
\bibitem[{Zhang et~al.(2021)Zhang, Lu, Zhang, Chen, Xiong and
  Zhang}]{zhang2021critical}
\bibinfo{author}{Zhang, Y.}, \bibinfo{author}{Lu, X.}, \bibinfo{author}{Zhang,
  X.}, \bibinfo{author}{Chen, Y.}, \bibinfo{author}{Xiong, H.},
  \bibinfo{author}{Zhang, L.}, \bibinfo{year}{2021}.
\newblock \bibinfo{title}{Experimental investigation of critical suction
  velocity of coarse solid particles in hydraulic collecting}.
\newblock \bibinfo{journal}{Acta Mech. Sin.} \bibinfo{volume}{37},
  \bibinfo{pages}{613--619}.
\newblock \DOIprefix\doi{10.1007/s10409-020-01022-6}.
\bibitem[{Zhao et~al.(2018)Zhao, Xiao, Peng and Zhang}]{zhao2018suction}
\bibinfo{author}{Zhao, G.}, \bibinfo{author}{Xiao, L.}, \bibinfo{author}{Peng,
  T.}, \bibinfo{author}{Zhang, M.}, \bibinfo{year}{2018}.
\newblock \bibinfo{title}{Experimental research on hydraulic collecting
  spherical particles in deep sea mining}.
\newblock \bibinfo{journal}{Energies} \bibinfo{volume}{11},
  \bibinfo{pages}{1938}.
\newblock \DOIprefix\doi{10.3390/en11081938}.

\end{thebibliography}
